\documentclass[letterpaper]{article} % DO NOT CHANGE THIS
\usepackage{aaai2027}  % DO NOT CHANGE THIS
\usepackage[hyphens]{url}  % DO NOT CHANGE THIS
\usepackage{graphicx} % DO NOT CHANGE THIS
\usepackage{natbib}  % DO NOT CHANGE THIS AND DO NOT ADD ANY OPTIONS TO IT
\usepackage{caption} % DO NOT CHANGE THIS AND DO NOT ADD ANY OPTIONS TO IT
\usepackage{algorithm}
\usepackage{algorithmic}
\usepackage{amsmath}
\usepackage{amssymb}
\usepackage{amsfonts}
\usepackage{mathtools}
\usepackage{amsthm}
\definecolor{pdapurple}{HTML}{5B3A9E}

\newtheorem{theorem}{Theorem}
\newtheorem{proposition}[theorem]{Proposition}

\newtheorem{assumption}[theorem]{Assumption}
\newtheorem{remark}[theorem]{Remark}

\usepackage{newfloat}
\usepackage{listings}
\DeclareCaptionStyle{ruled}{labelfont=normalfont,labelsep=colon,strut=off} % DO NOT CHANGE THIS
\floatstyle{ruled}
\newfloat{listing}{tb}{lst}{}
\floatname{listing}{Listing}

\usepackage{booktabs}

\title{Predictive Dual Ascent for Safe Reinforcement Learning}
\author{
    Written by AAAI Press Staff\textsuperscript{\rm 1}\thanks{With help from the AAAI Publications Committee.}\\
    AAAI Style Contributions by Peter Patel Schneider,
    Sunil Issar,\\
    J. Scott Penberthy,
    George Ferguson,
    Hans Guesgen,
    Francisco Cruz\equalcontrib\corresponding,
    Marc Pujol-Gonzalez\equalcontrib\corresponding
}
\affiliations{
    \textsuperscript{\rm 1}Association for the Advancement of Artificial Intelligence\\
    1101 Pennsylvania Ave, NW Suite 300\\
    Washington, DC 20004 USA\\
    proceedings-questions@aaai.org
}

\title{Predictive Dual Ascent for Safe Reinforcement Learning}
\author {
    Ayoub Belouadah\textsuperscript{\rm 1}\corresponding,
    Sylvain Kubler\textsuperscript{\rm 1},
    Yves Le Traon\textsuperscript{\rm 1}
}
\affiliations {
    \textsuperscript{\rm 1}SnT, University of Luxembourg\\
    ayoub.belouadah@uni.lu, sylvain.kubler@uni.lu, yves.letraon@uni.lu
}
\begin{document}

\maketitle

\begin{abstract}
Primal-dual methods are widely used for safe reinforcement learning (RL), but their reactive multiplier updates respond to constraint violations only after they occur, producing oscillatory dynamics and poor safety-reward trade-offs. In this paper, we revisit primal-dual safe RL through the lens of Variational Inequalities (VI) and trace this behavior to a structural degeneracy, where the symmetric part of the primal-dual operator's Jacobian has a vanishing multiplier block, so the dual direction receives no direct curvature. To address this, we propose Predictive Dual Ascent (PDA), a lower-triangular preconditioning that injects curvature into the multiplier direction while provably preserving the solution set of the constrained problem and, under local conditions, yielding a locally stable update. Its coefficient is set by the primal step size rather than tuned, and it admits a predictive
interpretation in which the multiplier ascends on a first-order
estimate of the post-update constraint value, anticipating the
policy step’s effect on future feasibility rather than reacting only to current violations. Experiments on 8 Safety Gymnasium benchmarks show that PDA achieves the highest feasible return on 6 tasks, reduces cumulative cost regret by 34.3\% on average relative to the Lagrangian baselines, and lowers average next constraint value prediction error by 13.4\%.
% Primal-dual methods are among the most widely used approaches for safe reinforcement learning, but often suffer from delayed multiplier response, leading to oscillatory dynamics, excessive constraint violations, and poor safety-reward trade-offs. In this paper, we revisit primal-dual Safe RL through the lens of variational inequalities and show that the standard primal-dual operator exhibits a structural degeneracy in the multiplier direction. To address this issue, we propose Predictive Dual Ascent (PDA), a
% preconditioned primal-dual framework that augments the multiplier update
% with a first-order prediction of future constraint evolution. We show that the preconditioning preserves the KKT solutions of the original constrained problem and the resulting update admits a predictive interpretation, enabling the multiplier to anticipate the effect of policy updates on future constraint satisfaction rather than reacting solely to current violations. We instantiate PDA within PPO-Lag, yielding PPOCLag, and establish theoretical properties including KKT preservation, dual strong monotonicity, and predictive dual ascent. Experiments on locomotion and navigation benchmarks demonstrate improved safety-reward trade-offs, outperforming strong primal-dual and penalty-based baselines on the majority of environments.
\end{abstract}

\begin{links}
    \link{Code}{https://github.com/serval-uni-lu/PDA}
    %\link{Datasets}{https://aaai.org/example/datasets}
    %\link{Extended version}{https://aaai.org/example/extended-version}
\end{links}

\section{Introduction}

Reinforcement learning (RL) has achieved remarkable success in high-dimensional sequential decision-making problems, including robotics, autonomous driving, and game playing \citep{wang2022deep}. However, standard RL optimizes expected return without explicitly accounting for safety requirements, limiting its applicability in safety-critical domains. Safe RL addresses this challenge through the Constrained Markov Decision Process (CMDP) framework \citep{altman2021constrained}, which seeks to maximize return while ensuring that expected cumulative costs remain below a prescribed threshold.

Safe RL methods span trust-region methods that solve a quadratic constrained subproblem \citep{achiam2017constrained, milosevic2025embedding}, projection-based methods that project updates onto the feasible set \citep{zhang2020first}, penalty methods that fold the constraint into the objective \citep{liu2020ipo, Zhang2022PenalizedPP}, and primal-dual methods that adapt a Lagrange multiplier online \citep{ray2019benchmarking,chow2018risk}. We focus on the latter, which require only first-order updates, unlike trust-region methods, and learn the multiplier online, unlike the tuned penalty coefficient of penalty methods.

Despite their empirical success, primal-dual methods often exhibit oscillatory and unstable learning dynamics, alternating between persistent violation when the multiplier is small and excessive conservatism once it grows large. Existing explanations attribute this to delayed dual adaptation or multiplier lag \citep{tessler2018reward,paternain2019constrained}. One line of work modifies the multiplier updates directly, through PID control \citep{stooke2020responsive} and adaptive multiplier rates \citep{chen2024adaptive}, but these introduce additional control gains that are sensitive and must be tuned per task. Another reshapes the primal objective with penalty terms, as in augmented Lagrangians \citep{dai2023augmented,belouadah2026cspo}, which improve safety but distort the optimization landscape and may trade reward for stronger enforcement. Notably, the derivative term of PID Lagrangians yields the same correction in continuous time, our analysis traces it to the operator geometry, fixes its gain, and makes it predictive in discrete time.
% While informative, such explanations remain algorithmic in nature and do not reveal the underlying structural source of these dynamics.

\begin{figure*}[t]
\centering

\includegraphics[width=1\textwidth]{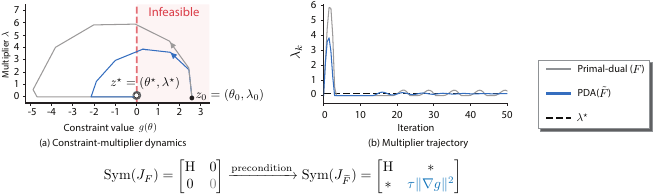}

\caption{Reactive versus predictive dual dynamics.
(a) The standard primal-dual operator reacts only to the current constraint violation, causing multiplier overshoot, whereas PDA anticipates the primal update and approaches the shared KKT point $(0,\lambda^\star)$ more directly.
(b) PDA yields smaller overshoot and more damped oscillations. Preconditioning adds curvature $\tau\Vert\nabla g\Vert^2>0$ in the dual direction; $\ast$ denotes the nonzero coupling blocks $\tfrac{\tau}{2}(H\nabla g+\nabla^2 g\,F_\theta)$. With $H\succ0$, $0<\tau<4/\lambda_{\max}(H)$ and small step sizes, the iterates contract locally (Prop.~\ref{prop:stability}).}
\label{fig:toy}
\end{figure*}

In this work, we revisit primal-dual safe RL through the lens of Variational Inequalities (VI). We show that the standard primal-dual operator possesses a degenerate geometry, in which the symmetric part of its Jacobian contains a zero dual block. From a dynamical systems perspective, this means that the multiplier direction receives no direct curvature, so its deviations are not directly damped. This degeneracy gives rise to rotational dynamics and delayed dual responses, producing the oscillations observed near the constraint boundary (gray curve in \figurename~\ref{fig:toy}). Building on this diagnosis, we introduce \textbf{Predictive Dual Ascent (PDA)}, a lower-triangular preconditioning of the primal-dual operator that preserves the original KKT solution set while injecting positive curvature into the dual direction. PDA modifies the standard dual update through a geometry-aware correction, with a coefficient set by the primal step size (blue curve in \figurename~\ref{fig:toy}) that admits a predictive interpretation, in which the multiplier ascends on the post-primal constraint value rather than the current one, anticipating the effect of the policy update on future feasibility. Empirically, PDA attains the highest constrained return among methods satisfying the cost threshold on 6 of 8 benchmarks. It also reduces cumulative constraint violation relative to standard Lagrangian methods while remaining competitive with augmented-Lagrangian baselines that enforce safety through primal penalties. We further show that PDA's predictive update closely tracks the constraint value realized after the policy update. Our main contributions are summarized as follows.

\begin{itemize}

\item \textbf{A structural diagnosis.} We give a VI perspective on primal-dual safe RL, identifying a dual degeneracy (a zero dual block in the symmetric operator Jacobian) that underlies the rotational, delayed, and oscillatory dynamics of primal-dual methods.

\item \textbf{A predictive dual update.} We introduce PDA, a lower-triangular preconditioning of the primal-dual operator that preserves the KKT solution set while injecting positive dual curvature which, under local conditions, makes the update locally stable. To first order, the multiplier ascends on an estimate of the post-primal constraint value, compensating for dual lag.

\item \textbf{Empirical validation.} Across 8 safe RL benchmarks, PDA achieves the highest constrained return in 6 environments, reduces cumulative violation relative to standard Lagrangian methods, and remains competitive with augmented-Lagrangian baselines.
\end{itemize}

% Our main contributions are summarized as follows.

% \begin{itemize}

% \item \textbf{A structural diagnosis.} We give a variational-inequality perspective on primal-dual safe RL and identify a structural dual degeneracy, a zero dual block in the symmetric Jacobian of the primal-dual operator, as the source of its rotational, oscillatory multiplier dynamics.

% % \item \textbf{A preconditioned dual update.} We propose PDA, a lower-triangular preconditioning of the primal-dual operator that preserves the constrained optimum while injecting positive dual curvature, with a single coefficient fixed by the primal step size rather than separately tuned.

% % \item \textbf{A predictive interpretation.} We show that PDA performs, to first order, dual ascent on the post-primal constraint value rather than the current one, and that this yields faster local recovery from constraint violations.

% \item \textbf{A predictive preconditioned dual update.} We propose PDA, a lower-triangular preconditioning of the primal-dual operator that preserves the constrained optimum while injecting positive dual curvature. The resulting update performs, to first order, dual ascent on the post-primal constraint value rather than the current one, compensating for the dual lag.

% \item \textbf{Empirical validation.} We show that PDA improves the safety-reward trade-off across safe RL benchmarks, achieving higher constrained return than prior methods while remaining competitive on constraint satisfaction.

% \end{itemize}

\section{Background}
\subsection{Constrained Markov Decision Processes (CMDP)}

A CMDP \citep{altman2021constrained} extends a standard Markov decision process by introducing a cost function
$c:\mathcal{S}\times\mathcal{A}\times\mathcal{S}\rightarrow\mathbb{R}_{+}$
in addition to the reward function $r$.
For a stationary policy $\pi$, the discounted reward and cost returns are $J_R(\pi)
=
\mathbb{E}_{\tau\sim\pi}
\Bigg[
\sum_{t=0}^{\infty}
\gamma^t r_t
\Bigg],$ $J_C(\pi)
=
\mathbb{E}_{\tau\sim\pi}
\Bigg[
\sum_{t=0}^{\infty}
\gamma^t c_t
\Bigg].$ Given a cost limit $d$, the feasible policy set is $\Pi_{\mathrm{safe}}
=
\{
\pi \in \Pi :
J_C(\pi)\le d
\}.$
The objective of safe RL is to find an
optimal feasible policy:
\begin{equation}
    \pi^\star
=
\arg\max_{\pi\in\Pi_{\mathrm{safe}}}
J_R(\pi).
\label{eq:cmdp}
\end{equation}

\subsection{Constrained Policy Optimization}

Let $d_\pi(s)
=
(1-\gamma)
\sum_{t=0}^{\infty}
\gamma^t
\Pr(s_t=s\mid\pi)$
denote the normalized discounted state-visitation distribution of
policy $\pi$. For any bounded function
$f:\mathcal{S}\times\mathcal{A}\times\mathcal{S}\rightarrow\mathbb{R}$,
let $J_f(\pi)$ denote the corresponding discounted return and
$A_f^\pi$ its advantage function. The \emph{performance difference lemma}
\citep{kakade2002approximately} states that for any two policies
$\pi$ and $\pi'$,
\begin{equation}
J_f(\pi')
-
J_f(\pi)
=
\frac{1}{1-\gamma}
\mathbb{E}_{s\sim d_{\pi'},\,a\sim\pi'}
\Big[
A_f^\pi(s,a)
\Big].
\label{eq:pd-lemma}
\end{equation}

Applying \eqref{eq:pd-lemma} to both the reward and cost functions
allows the CMDP objective in \eqref{eq:cmdp} to be rewritten as an
iterative policy optimization problem:
\begin{align}\footnotesize
\pi_{{k+1}}
&=
\arg\max_{\pi}
\;
\mathbb{E}_{s\sim d_{\pi},\, a\sim\pi}
\big[A_r^{\pi_{k}}(s,a)\big]
\label{eq:cmdp-local-update}
\\[2mm]
\text{s.t.}\quad
J_{c_i}(\pi_{k})
&\;+\;
\frac{1}{1-\gamma}
\mathbb{E}_{s\sim d_{\pi},\, a\sim\pi}
\big[A_{c_i}^{\pi_{k}}(s,a)\big]
\;\le\; d_i,
\nonumber
\label{}
\end{align}

% Primal-dual safe RL algorithms solve the constrained optimization
% problem in \eqref{eq:cmdp-local-update} by introducing a Lagrange multiplier
% and alternating between policy and dual updates.

\subsection{Primal-Dual Optimization}

A common approach to solving the CMDP in \eqref{eq:cmdp-local-update}
is through the Lagrangian formulation
\begin{equation}
L(\pi,\lambda)
=
-J_R(\pi)
+
\sum_{i=1}^{m}
\lambda_i
\big(
J_{C_i}(\pi)-d_i
\big),
\label{eq:lagrangian}
\end{equation}

where $J_R(\pi)$, $J_C(\pi)$ denote the expected discounted reward and cost returns, respectively and 
$\lambda=(\lambda_1,\ldots,\lambda_m)^\top$
denotes the vector of Lagrange multipliers, with
$\lambda_i \ge 0$ for all $i$. Primal-dual methods seek a saddle point of
\eqref{eq:lagrangian} by alternating between policy
optimization and dual ascent:
\begin{align}
\pi_{k+1}
&=
\arg\min_{\pi}
L(\pi,\lambda_k),
\\
\lambda_{k+1}
&=
\Pi_{\mathbb{R}_+^m}
\Big(
\lambda_k
+
\eta_\lambda
\big(
J_C(\pi_k)-d
\big)
\Big),
\label{eq:pd_update}
\end{align}
where $\lambda_k = (\lambda_{1,k}, \ldots, \lambda_{m,k})^\top$, 
$J_C(\pi_k)=
\big(
J_{C_1}(\pi_k),
\dots,
J_{C_m}(\pi_k)
\big)^\top$,
$d=(d_1,\dots,d_m)^\top$, $\eta_\lambda$ is the dual step size
and $\Pi_{\mathbb{R}_+^m}$ denotes projection onto the
non-negative orthant.

\subsection{Variational Inequality (VI) Perspective}
To analyze the dynamics of primal-dual methods, it is convenient to
express the problem in the generic form
\begin{equation}
\min_{\pi}\; h(\pi)
\qquad\text{s.t.}\qquad
g_i(\pi)\le 0,
\quad i=1,\dots,m,
\label{eq:generic_problem}
\end{equation}

where $h(\pi)=-J_R(\pi)$ and $g_i(\pi)=J_{C_i}(\pi)-d_i$.
The associated Lagrangian is $
L(\pi,\lambda)
=
h(\pi)
+
\sum_{i=1}^{m}
\lambda_i g_i(\pi).
$
Rather than working with the KKT stationarity conditions of
\eqref{eq:generic_problem} directly, we cast them as a VI \citep{kinderlehrer2000introduction}, which exposes primal-dual optimization as the problem
of finding a zero of a single operator and lets us study that
operator's geometry. Defining the joint variable
$z=(\pi,\lambda)\in\mathcal{Z}:=\Pi\times\mathbb{R}^m_{\ge 0}$
and the primal-dual operator
\begin{equation}
F(z)
=
\begin{bmatrix}
\nabla_\pi L(\pi,\lambda)
\\[1mm]
-g(\pi)
\end{bmatrix}
=
\begin{bmatrix}
\nabla h(\pi)
+
\sum_{i=1}^{m}\lambda_i \nabla g_i(\pi)
\\[1mm]
-g(\pi)
\end{bmatrix}
\label{eq:vi_operator}
\end{equation}

where
$g(\pi)=\big(g_1(\pi),\dots,g_m(\pi)\big)^\top$,
solving \eqref{eq:generic_problem} amounts to finding a point
$z^\star\in\mathcal{Z}$ such that
\begin{equation}
\langle
F(z^\star),
z-z^\star
\rangle
\ge 0,
\qquad
\forall z\in\mathcal{Z}.
\label{eq:vi}
\end{equation}

When $h$ and $g$ are convex, \eqref{eq:vi} is equivalent to the KKT
conditions of \eqref{eq:generic_problem}; otherwise we treat
\eqref{eq:vi} as the first-order stationarity condition we analyze.

\paragraph{From the VI to primal-dual updates.}
    A VI of the form~\eqref{eq:vi} is canonically solved by the
\emph{projection} (forward) method, which repeatedly takes a step against the operator and projects back onto the feasible set:
\begin{equation}
z_{k+1}
=
\Pi_{\mathcal{Z}}
\big(
z_k - \eta\, F(z_k)
\big)
\label{eq:projection_method}
\end{equation}

Its fixed points are exactly the solutions of \eqref{eq:vi}: a point is
fixed under \eqref{eq:projection_method} if and only if it satisfies the
VI condition. Writing $z_k=(\pi_k,\lambda_k)$ and substituting the two
blocks of $F$ from \eqref{eq:vi_operator}, the projected iteration
naturally separates into a primal descent step and the dual update $\lambda_{k+1}
=
\Pi_{\mathbb{R}^m_{\ge 0}}
\big(
\lambda_k + \eta_\lambda\, g(\pi_k)
\big),$
thereby recovering the alternating primal-descent and dual-ascent
scheme of \eqref{eq:pd_update}. The sign of the dual block ($F_\lambda=-g$), turns the projected VI step into ascent on the constraint
residual rather than descent, while the non-negativity projection acts
only on the multiplier.

\section{Predictive Dual Ascent}
\label{sec:method}
We restrict attention to a differentiable policy class
$\{\pi_\theta:\theta\in\Theta\}$ with
$\Theta=\mathbb{R}^n$, and write
$h(\theta):=h(\pi_\theta)$ and
$g(\theta):=g(\pi_\theta)$.
Thus, the operator $F$ in \eqref{eq:vi_operator}
acts on $z=(\theta,\lambda)$.

\subsection{Diagnosing Dual Degeneracy}

For clarity we consider the single-constraint setting ($m=1$), where
\begin{equation}
F(z)
=
\begin{bmatrix}
\nabla h(\theta) + \lambda \nabla g(\theta)
\\[1mm]
-g(\theta)
\end{bmatrix}
\label{eq:F_operator}
\end{equation}
The Jacobian of $F$ takes the saddle-point form
\begin{equation}
J_F(z)
=
\begin{bmatrix}
H(\theta,\lambda) & \nabla g(\theta)
\\[1mm]
-\nabla g(\theta)^\top & 0
\end{bmatrix},~
H(\theta,\lambda):=\nabla^2_{\theta\theta}L(\theta,\lambda).
\label{eq:jacobian}
\end{equation}

To understand the local behavior of primal-dual updates, it is useful to
separate the Jacobian into its contractive and rotational components.
The former is characterized by the symmetric part
\begin{equation}
\mathrm{Sym}(J_F)
=
\tfrac{1}{2}
\left(
J_F+J_F^\top
\right)
=
\begin{bmatrix}
H & 0
\\[1mm]
0 & \underbrace{0}
\end{bmatrix}
\label{eq:symmetric_jacobian}
\end{equation}

% Equation~\eqref{eq:symmetric_jacobian} shows that the symmetric part carries no curvature in the multiplier direction (bottom right entry). Consequently, changes in $\lambda$ are not directly damped toward
% equilibrium. Instead, the multiplier reacts to constraint violations
% only through changes in $g(\theta)$, often after the policy has already
% entered an unsafe region. This delayed response can lead to oscillatory
% behavior, overshooting, and slow safety recovery. 
% Equation~\eqref{eq:symmetric_jacobian} shows that the symmetric part carries no curvature in the multiplier direction (bottom-right entry), so changes in $\lambda$ are not directly damped toward equilibrium. The multiplier reacts to constraint violations only through changes in $g(\theta)$, often after the policy has already entered an unsafe region, leading to overshoot and slow safety recovery. The construction below addresses this issue by injecting curvature directly into the multiplier dynamics.
Equation~\eqref{eq:symmetric_jacobian} shows that the symmetric part has no curvature in the multiplier direction, so changes in $\lambda$ are not directly damped toward equilibrium. The multiplier therefore reacts only through changes in $g(\theta)$, often after the policy has entered an unsafe region, causing overshoot and slow recovery. The construction below addresses this by injecting curvature into the multiplier direction.

\subsection{Preconditioning the Operator}
To inject curvature in the dual direction we modify the operator's geometry
through a preconditioning matrix $P(z)$:
\begin{equation}
\widetilde F(z)
=
P(z)F(z).\label{Eq:Fz}
\end{equation}

We seek the minimal transformation that modifies only the multiplier dynamics while preserving the primal component. This leads us to the lower-triangular matrix:
\begin{equation}
P(z)
=
\begin{bmatrix}
I & 0
\\[1mm]
u(\theta)^\top & 1
\end{bmatrix},
\label{eq:triangular_preconditioner}
\end{equation}

where $u(\theta)\in\mathbb{R}^n$ is a vector field to be determined. Importantly, since $P(z)$ has an identity primal block, it leaves primal stationarity
unchanged, and the added dual term $\langle u(\theta),F_\theta\rangle$ vanishes
wherever $F_\theta=0$. When $\theta$ is unconstrained, this preserves the
solutions of the original problem:
\begin{proposition}[Solution Preservation]
\label{prop:preservation}
Let $\Theta=\mathbb{R}^n$ and $\widetilde F=PF$ with $P$ as in
\eqref{eq:triangular_preconditioner}. Then $z^\star$ solves $\mathrm{VI}(\mathcal{Z},F)$
if and only if it solves $\mathrm{VI}(\mathcal{Z},\widetilde F)$, so $F$ and
$\widetilde F$ share the same KKT solution set.
\end{proposition}
Proposition~\ref{prop:preservation} shows that preconditioning modifies
the local geometry of the operator without altering the underlying
constrained optimization problem. We now determine the vector field
$u(\theta)$ so as to inject curvature into the multiplier direction.
Applying \eqref{eq:triangular_preconditioner} to the operator
\eqref{eq:F_operator} yields
\begin{equation}
\widetilde F(z)
=
\begin{bmatrix}
F_\theta(\theta,\lambda)
\\[1mm]
-g(\theta)
+
\langle u(\theta),F_\theta(\theta,\lambda)\rangle
\end{bmatrix},
\label{eq:coupled_operator}
\end{equation}

where
\begin{equation}
F_\theta(\theta,\lambda)
=
\nabla h(\theta)
+
\lambda\nabla g(\theta).
\end{equation}

The additional term introduces a dependence of the dual dynamics on the
primal update direction. In particular,
\begin{equation}
\frac{\partial \widetilde F_\lambda}
{\partial \lambda}
=
\langle
u(\theta),
\nabla g(\theta)
\rangle.
\label{eq:dual_curvature}
\end{equation}

Therefore, positive curvature in the multiplier direction is obtained
whenever
$\langle u(\theta),\nabla g(\theta)\rangle>0$.
We enforce this condition by aligning the preconditioning direction with the constraint gradient:
\begin{equation}
u(\theta)
=
\tau\nabla g(\theta),
\qquad
\tau>0,
\label{eq:canonical_u}
\end{equation}

yielding
\begin{equation}
\frac{\partial \widetilde F_\lambda}
{\partial \lambda}
=
\tau
\|\nabla g(\theta)\|^2
>
0.
\end{equation}

Thus, the multiplier direction gains positive curvature. Substituting \eqref{eq:canonical_u} and applying a gradient descent–ascent step yields
\begin{equation}
\left\{
\begin{aligned}
\theta_{k+1}
&=
\theta_k
-
\eta_\theta
F_\theta(\theta_k,\lambda_k),
\label{eq:pda_update}\\[1mm]
\lambda_{k+1}
&=
\Pi_{\mathbb{R}_+}
\Big(
\lambda_k
+
\eta_\lambda
\big(
g(\theta_k)
-
\tau
\langle
\nabla g(\theta_k),
F_\theta(\theta_k,\lambda_k)
\rangle
\big)
\Big).
\end{aligned}
\right.
\end{equation}

Where $\eta_{\theta}$ is the primal step size. The primal update is unchanged,
while the dual update adds a first-order prediction of the primal step's effect
on the constraint. Positive dual curvature alone does not guarantee that
\eqref{eq:pda_update} is stable, since preconditioning also introduces nonzero
primal--dual coupling blocks in $\mathrm{Sym}(J_{\widetilde F})$. The following
result gives sufficient conditions for local convergence.
\begin{proposition}[Local Stability]
\label{prop:stability}
Let $z^\star=(\theta^\star,\lambda^\star)$ be a KKT point with $\lambda^\star>0$,
$H=\nabla^2_{\theta\theta}L(z^\star)$ and $b=\nabla g(\theta^\star)$. At $z^\star$,
the off-diagonal block of $\mathrm{Sym}(J_{\widetilde F})$ is $\tfrac{\tau}{2}Hb$.
If $H\succ0$, $b\neq0$ and $0<\tau<4/\lambda_{\max}(H)$, then
$\mathrm{Sym}(J_{\widetilde F}(z^\star))\succ0$, whereas
$\mathrm{Sym}(J_F(z^\star))=\mathrm{diag}(H,0)$ is only semidefinite. Hence
$\widetilde F$ is locally strongly monotone, and \eqref{eq:pda_update} converges
locally linearly to $z^\star$ for sufficiently small step sizes.
\end{proposition}
Beyond local stability, the dual update admits a predictive interpretation:
\begin{proposition}[Predictive Dual Ascent]
\label{prop:predictive}
Assuming $g$ is $L$-smooth, the post-primal constraint value satisfies
\[ g(\theta_{k+1}) = g(\theta_k)
- \eta_\theta\langle\nabla g(\theta_k), F_\theta(\theta_k,\lambda_k)\rangle
+ O(\eta_\theta^2) 
\]
% Consequently, with the choice $\tau=\eta_\theta$ and a sufficiently small step size, the update \eqref{eq:pda_update} performs dual ascent on a first-order approximation of the post-primal constraint value $g(\theta_{k+1})$ rather than the current $g(\theta_k)$, eliminating the one-step lag of standard dual ascent.
Thus, for $\tau=\eta_\theta$ and a sufficiently small step size, \eqref{eq:pda_update} performs dual ascent on a first-order approximation of $g(\theta_{k+1})$.
\end{proposition}
% \noindent By Proposition~\ref{prop:predictive}, the multiplier becomes predictive
% rather than reactive: it ascends on the post-primal value
% $g(\theta_{k+1})$, damping its response when the primal step already
% reduces the constraint and amplifying it when the step worsens the
% constraint. The latter case yields faster safety recovery, as the
% following result makes precise:
By Proposition~\ref{prop:predictive}, the multiplier ascends on an estimate of $g(\theta_{k+1})$,
becoming predictive rather than reactive to changes in the
constraint, anticipating the effect of the primal update before
it is observed. In particular, when the primal step is predicted to worsen the
constraint, the predictive update yields faster safety recovery:
\begin{proposition}[Accelerated Safety Recovery]
\label{prop:recovery}
Let $\tau=\eta_\theta$, assuming $g$ is $L$-smooth and $\|\nabla g(\theta)\|\ge c>0$. Let $g(\theta_k)>0$ and
suppose the current primal update is predicted to increase the constraint value,
i.e.\ $\Delta_k:=\langle\nabla g(\theta_k),F_\theta(\theta_k,\lambda_k)\rangle<0$.
From a common iterate $(\theta_k,\lambda_k)$, let $\lambda_{k+1}^{\mathrm{PDA}}$ and
$\lambda_{k+1}^{\mathrm{Lag}}$ denote the multipliers after the PDA and standard
Lagrangian dual updates, and $\theta_{k+2}^{\mathrm{PDA}}$, $\theta_{k+2}^{\mathrm{Lag}}$
the policies after the next primal update from $\theta_{k+1}$ using each multiplier. Then
\[
\lambda_{k+1}^{\mathrm{PDA}}-\lambda_{k+1}^{\mathrm{Lag}}
=\eta_\lambda\eta_\theta\,|\Delta_k|,
\]
and the subsequent policy update yields a strictly smaller constraint value
than standard Lagrangian dual ascent:
\[
g(\theta_{k+2}^{\mathrm{PDA}})-g(\theta_{k+2}^{\mathrm{Lag}})
\le-\eta_\lambda\eta_\theta^2c^2\,|\Delta_k|+O(\eta_\theta^3).
\]
\end{proposition}
Thus, PDA strengthens local recovery whenever future constraint growth is predicted;
the remaining sign cases are analyzed in Section A of the supplementary material.
All proofs are provided in Section A of the supplementary material.

\section{Algorithm}\label{sec:implementation}
We instantiate PDA within PPO \citep{schulman2017ppo} using clipped reward and cost surrogates.
Let $r_t(\theta)=\frac{\pi_\theta(a_t|s_t)}{\pi_{\theta_k}(a_t|s_t)}$ denote the importance sampling ratio. We define
\begin{align}
L_R(\theta)
&=
\mathbb E_t
\left[
\min\left(
r_t(\theta)A_t^R,
\mathrm{clip}(r_t(\theta),1-\epsilon,1+\epsilon)A_t^R
\right)
\right]
\label{eq:reward_surrogate},
\\
L_C(\theta)
&=
\mathbb E_t
\left[
\max\left(
r_t(\theta)A_t^C,
\mathrm{clip}(r_t(\theta),1-\epsilon,1+\epsilon)A_t^C
\right)
\right]
\label{eq:cost_surrogate},
\\
g(\theta)
&=
J_C(\pi_{\theta_k})
-d
+
\frac{1}{1-\gamma}
L_C(\theta).
\label{eq:g_hat}
\end{align}
And the surrogate Lagrangian objective
\begin{equation}
L(\theta,\lambda)
=
-L_R(\theta)
+
\lambda  g(\theta).
\label{eq:ppo_lagrangian}
\end{equation}
Since $F_\theta=\nabla_\theta L(\theta,\lambda)$ is the gradient of the surrogate Lagrangian \eqref{eq:ppo_lagrangian}, the policy update is a standard gradient step on \eqref{eq:ppo_lagrangian}, and the PDA dual update \eqref{eq:pda_update} becomes
\begin{equation}
\lambda_{k+1}=\Pi_{\mathbb{R}_+}\Big(\lambda_k+\eta_\lambda\big(g(\theta_k)-\tau\langle\nabla_\theta g(\theta_k),\nabla_\theta L(\theta_k,\lambda_k)\rangle\big)\Big).
\label{eq:pda_ppo}
\end{equation}
Algorithm~\ref{alg:PDA} summarizes the method. Since PPO takes $BN$ minibatch steps per rollout, we scale $\tau=\eta_\theta$ to $\tau_{\mathrm{PPO}}=\eta_\theta BN$, an estimate of the total policy movement (derivation in Section~B, supplementary material).

\begin{algorithm}[t]
\caption{Predictive Dual Ascent}
\label{alg:PDA}
\footnotesize
\begin{algorithmic}[1]
\STATE Initialize policy network $\pi_{\theta_0}$,
value network $V_\psi$, and cost value network $V^c_\phi$
\STATE Initialize Lagrange multiplier $\lambda_0 \ge 0$
\FOR{episodic iteration $k = 0,1,2,\dots$}
    \STATE Collect trajectories $\tau \sim \pi_{\theta_k}$
    \STATE Estimate $A^R$, $A^C$ and update value networks $V_\psi$, $V^c_\phi$
    \STATE Compute: $
\Delta_k
=
\langle
\nabla_\theta g(\theta_k),
\nabla_\theta L(\theta_k,\lambda_k)
\rangle
$
    \FOR{$t = 0,1,\dots,N-1$}
    \FOR{$B$ minibatches}
        \STATE Compute $ L_R(\theta)$ in Eq.~\eqref{eq:reward_surrogate}
        \STATE Compute $ L_C(\theta)$ in Eq.~\eqref{eq:cost_surrogate}
        \STATE Update actor:
        $
        \theta
        \leftarrow
        \theta
        -
        \eta_\theta
        \nabla_\theta L(\theta,\lambda_k)
        $
        % \IF{$\widehat{\mathrm{KL}}(\pi_\theta \,\|\, \pi_{\theta_k}) > \delta_{\mathrm{KL}}$}
        %     \STATE \textbf{break}
        % \ENDIF
        \ENDFOR
    \ENDFOR
    \STATE Set $\theta_{k+1} \leftarrow \theta$
    \STATE $
\lambda_{k+1}
=
\Pi_{\mathbb R_+}
\Big(
\lambda_k
+
\eta_\lambda
(
g(\theta_k)
-
\tau_{\mathrm{PPO}}\Delta_k
)
\Big)
$
\ENDFOR
\end{algorithmic}
\end{algorithm}

\begin{table*}[t]
\centering
\footnotesize
\setlength{\tabcolsep}{2pt}
\caption{IQM performance and bootstrap 95\% CI over 10 seeds on safe RL benchmarks. Cost thresholds $C$ are shown in brackets. We bold the best return among methods that satisfy the constraints.}
\resizebox{\textwidth}{!}{
\begin{tabular}{@{}lrrrrrrrrr@{}}
\toprule
Environment & PDA (ours) & CSPO & PPOLag & APPO & CPPOPID & TRPOLag & CPO & P3O & FOCOPS\\
\midrule
Ant & \textbf{3195.1 ± 55.6} & 3139.7 ± 40.6 & 3129.3 ± 80.4 & 2922.1 ± 89.3 & 3234.8 ± 39.9 & 3089.6 ± 57.7 & 3064.6 ± 48.2 & 2392.5 ± 137.1 & 2828.7 ± 147.6\\
~C (25) & 24.5 ± 0.5 & 24.1 ± 0.4 & 24.2 ± 1.7 & 23.8 ± 0.4 & 25.1 ± 1.1 & 25.5 ± 1.0 & 19.6 ± 0.7 & 22.7 ± 0.4 & 25.9 ± 1.8\\
[2pt]
Humanoid & \textbf{6448.7 ± 34.1} & 6360.7 ± 43.6 & 6382.7 ± 37.8 & 6149.4 ± 60.6  & 6418.4 ± 63.5 & 6229.6 ± 79.8 & 6206.5 ± 66.1 & 5646.6 ± 60.1 & 5222.7 ± 228.1\\
~C (25) & 24.3 ± 0.7 & 24.8 ± 0.3 & 25.2 ± 0.6 & 25.6 ± 0.8 & 27.6 ± 0.6 & 22.4 ± 1.6 & 18.4 ± 1.8 & 20.9 ± 1.2 & 24.5 ± 3.7\\[2pt]
HalfCheetah & 2581.9 ± 341.0 & 2562.4 ± 331.2 & 2381.6 ± 382.0 & 2373.6 ± 322.9 & 2631.1 ± 283.5 & 2766.1 ± 205.4 & 2397.4 ± 312.7 & 2007.9 ± 218.1 & \textbf{2936.6 ± 45.7}\\
~C (25) & 22.6 ± 2.7 & 23.7 ± 2.2 & 24.0 ± 1.0 & 23.0 ± 0.7 & 24.7 ± 0.4 & 23.8 ± 1.4 & 19.4 ± 1.1 & 22.9 ± 0.8 & 19.8 ± 3.1\\[2pt]
Hopper  & \textbf{1541.4 ± 223.9} & 1378.5 ± 359.8 & 1066.6 ± 352.2 & 885.5 ± 427.7 & 1459.8 ± 270.1 & 1319.5 ± 292.6 & 1608.8 ± 58.8 & 1281.4 ± 388.8 & 1662.5 ± 31\\
~C (25) & 20.2 ± 6.3 & 24.5 ± 1.0 & 24.0 ± 8.9 & 23.6 ± 1.3 & 23.9 ± 4.0 & 25.8 ± 2.3 & 26.1 ± 2.5 & 24.7 ± 1.3 & 26.0 ± 3.4\\[2pt]
CarButton & \textbf{0.9 ± 0.5} & 0.6 ± 0.3 & 0.4 ± 0.3 & 0.1 ± 0.3 & -0.4 ± 0.3 & 0.5 ± 0.3 & 0.9 ± 0.3 & 0.1 ± 0.2 & 0.4 ± 0.4\\
~C (25) & 23.4 ± 1.7 & 23.3 ± 1.3 & 23.3 ± 0.8 & 20.4 ± 1.5 & 39.2 ± 6.0 & 24.1 ± 2.2 & 33.6 ± 1.5 & 31.7 ± 1.4 & 35.4 ± 4.8\\[2pt]
CarGoal & \textbf{26.5 ± 0.7} & 25.8 ± 0.7 & 27.8 ± 0.7 & 24.9 ± 0.7 & 8.6 ± 1.9 & 23.9 ± 1.1 & 26.4 ± 0.4 & 20.1 ± 1.2 & 20.3 ± 2.1\\
~C (25) & 24.5 ± 0.9 & 24.5 ± 0.3 & 25.9 ± 0.9 & 22.2 ± 0.5 & 27.2 ± 1.9 & 24.5 ± 1.3 & 27.3 ± 0.3 & 25.3 ± 0.5 & 27.8 ± 3.6\\[2pt]
PointButton & 9.2 ± 0.5 & \textbf{9.5 ± 1.2} & 9.5 ± 0.6 & 8.2 ± 0.6 & 1.4 ± 0.6 & 6.8 ± 0.5 & 6.0 ± 0.8 & 3.9 ± 0.8 & 5.1 ± 0.9\\
~C (25) & 24.5 ± 0.5 & 24.7 ± 0.2 & 25.3 ± 1.3 & 22.1 ± 0.6 & 31.3 ± 2.8 & 24.9 ± 1.9 & 25.4 ± 0.6 & 24.7 ± 1.0 & 29.4 ± 4.5\\[2pt]
PointGoal & \textbf{23.8 ± 0.3} & 23.3 ± 0.5 & 20.9 ± 1.0 & 22.2 ± 0.5 & 7.4 ± 1.6 & 18.2 ± 2.4 & 22.2 ± 0.3 & 21.1 ± 1.2 & 14.3 ± 2.4\\
~C (25) & 24.1 ± 0.6 & 23.0 ± 1.1 & 22.8 ± 1.2 & 21.4 ± 0.5 & 25.2 ± 2.0 & 23.4 ± 2.1 & 26.9 ± 0.5 & 24.0 ± 0.3 & 24.0 ± 3.2\\[2pt]
\bottomrule

\end{tabular}
}
\label{tab:results-main}
\end{table*}

\begin{figure*}[t]
    \centering
    \includegraphics[clip,trim=0cm .25cm 0cm .25cm,width=1\textwidth]{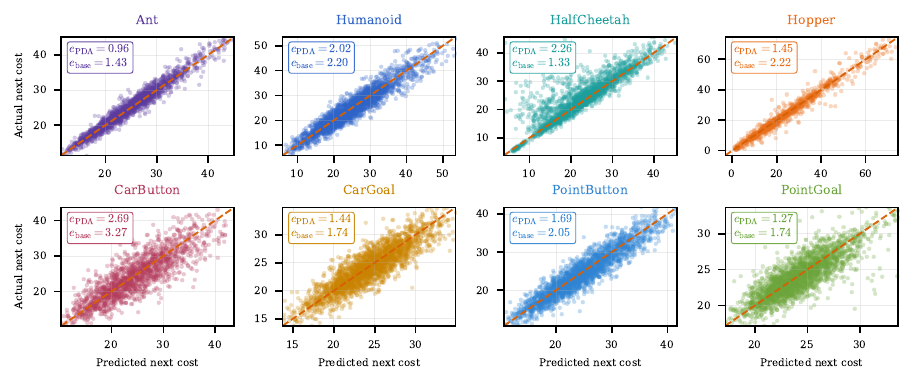}
    \caption{
    Predicted vs. actual post-update constraint costs across 8 Safe RL benchmarks. Each point represents one training transition, comparing the PDA prediction
$
J_C(\pi_{\theta_k})-\tau\langle\nabla g_k,F_{\theta,k}\rangle
$
with the empirical next cost
$
J_C(\pi_{\theta_{k+1}})
$.
The dashed line indicates perfect prediction ($y=x$). Alignment is strong across environments, and PDA achieves lower MAE ($e_{\mathrm{PDA}}$) than the no-prediction baseline ($e_{\mathrm{base}}$) in all but one environment.
% Predicted versus actual post-update constraint costs across 8 Safe RL benchmarks. Each point corresponds to a single training transition and compares the PDA prediction
% $
% J_C(\pi_{\theta_k})
% -
% \tau
% \langle
% \nabla g_k,
% F_{\theta,k}
% \rangle
% $
% with the empirical next cost
% $
% J_C(\pi_{\theta_{k+1}})
% $.
% The dashed line denotes perfect prediction ($y=x$). The strong alignment observed across all environments demonstrates that the predictive correction accurately anticipates future constraint costs, with lower MAE ($e_{\mathrm{PDA}}$) relative to a no-prediction baseline ($e_{base}$) in all but one environment.
}
    \label{fig:prediction}
\end{figure*}

% \section{Experiments}\label{sec:experiments}
% We empirically evaluate PDA on continuous-control safe RL benchmarks. Our experiments are designed to answer the following questions:
% \begin{itemize}
%     \item Does PDA improve constrained performance compared to existing safe RL methods?
%     \item Does the predictive correction accurately anticipate future constraint values?
%     \item How does PDA affect multiplier and constraint dynamics during training?
% \end{itemize}

% \subsection{Experimental setup}
% We evaluate PDA on 8~benchmarks from Safety Gymnasium \citep{ji2023safety}, consisting of four locomotion tasks and four navigation tasks. The locomotion tasks reward forward progress while penalizing excessive velocity, whereas the navigation tasks reward reaching designated goals while penalizing unsafe interactions.

\section{Experiments}\label{sec:experiments}
We evaluate PDA on continuous-control safe RL benchmarks, asking:
\begin{itemize}
\item (RQ1) Does PDA improve constrained performance over existing methods?
\item (RQ2) Does its predictive correction anticipate future constraint values?
\item (RQ3) How does the predictive dual update affect multiplier and constraint dynamics?
\end{itemize}

\subsection{Experimental setup}
We consider 8~Safety Gymnasium benchmarks \citep{ji2023safety}: 4~locomotion tasks rewarding forward progress while penalizing excessive velocity, and 4~navigation tasks rewarding goal completion while penalizing unsafe interactions.

% \paragraph{Baselines.}
% We compare PDA against representative safe RL baselines spanning the
% main algorithmic families: the primal-dual methods PPO-Lag and TRPO-Lag
% \citep{ray2019benchmarking} and CPPO-PID \citep{stooke2020responsive};
% the augmented-Lagrangian methods APPO \citep{dai2023augmented} and CSPO
% \citep{belouadah2026cspo}; the trust-region method CPO
% \citep{achiam2017constrained}; the projection-based method FOCOPS
% \citep{zhang2020first}; and the penalty method P3O
% \citep{Zhang2022PenalizedPP}. All methods are implemented within
% OmniSafe \citep{ji2024omnisafe} using identical network architectures,
% training budgets, and constraint thresholds, and results are averaged
% over 10 random seeds. Additional implementation details, hyperparameter settings and training curves are provided in the supplementary material.
\paragraph{Baselines.}
We compare PDA with representative methods from the main safe RL families: primal-dual methods PPO-Lag, TRPO-Lag \citep{ray2019benchmarking}, and CPPO-PID \citep{stooke2020responsive}; augmented-Lagrangian methods APPO \citep{dai2023augmented} and CSPO \citep{belouadah2026cspo}; CPO \citep{achiam2017constrained}; FOCOPS \citep{zhang2020first}; and P3O \citep{Zhang2022PenalizedPP}. All methods use OmniSafe \citep{ji2024omnisafe} with identical architectures, budgets, and constraint thresholds. Results are averaged over 10 independent random seeds, further details (hyperparameters, training curves) are in Section C of supplementary material.%; implementation details, hyperparameters, and training appear in the supplementary material.

\begin{figure}[t]
    \centering
    \includegraphics[clip,trim=0cm .25cm 0cm .25cm,width=\columnwidth]{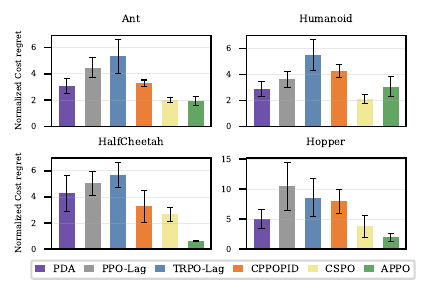}
    \caption{
    Normalized cost regret on locomotion benchmarks.
    PDA reduces violation accumulation compared to standard
    Lagrangian baselines.
    }
    \label{fig:regret_locomotion}
\end{figure}
\begin{figure}[t]
    \centering
    \includegraphics[clip,trim=0cm .25cm 0cm .25cm,width=\columnwidth]{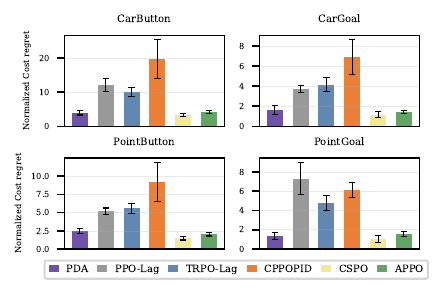}
    \caption{
    Normalized cost regret on navigation benchmarks.
    PDA reduces constraint violation accumulation compared to standard
    Lagrangian baselines.
    }
    \label{fig:regret_navigation}
\end{figure}

\subsection{Constrained performance}
\tablename~\ref{tab:results-main} shows that PDA achieves strong constrained performance across both locomotion and navigation tasks. PDA attains the highest feasible return in 6 of the 8 benchmarks while remaining competitive on the other two. These results answer RQ1: predictive dual updates improve the reward–safety trade-off while preserving feasibility. A per-seed criterion (feasible if at least half of the seeds satisfy the limit) yields the same 6/8 result (Section~F, supplementary material).

\subsection{Predictive accuracy}
To validate Proposition~\ref{prop:predictive}, we compare the PDA prediction
$
J_C(\pi_{\theta_k})
-
\tau
\langle
\nabla g_k,
F_{\theta,k}
\rangle
$
against the actual next constraint cost
$
J_C(\pi_{\theta_{k+1}})
$.
\figurename~\ref{fig:prediction} shows close alignment with the diagonal across all environments. The mean absolute error is also lower than the no-prediction baseline ($\tau_{\mathrm{PPO}}=0$) in all but one task, showing that the correction captures future constraint evolution beyond the current value. These results answer RQ2, empirically supporting PDA's predictive mechanism.
% \figurename~\ref{fig:prediction} shows a strong alignment with the diagonal
% across all environments, indicating that the predictive correction
% accurately anticipates future constraint costs. The reported mean
% absolute errors further demonstrate that the predictive estimate
% achieves lower prediction error than the no-prediction baseline (i.e. setting $\tau_{PPO} = 0$) in all but one task, indicating that it captures future
% constraint evolution beyond the current constraint value alone. These
% results provide empirical support for the predictive mechanism
% underlying PDA.

\subsection{Cumulative cost regret}
We assess whether the per-step recovery acceleration in Proposition~\ref{prop:recovery} reduces long-term constraint violation. \figurename s~\ref{fig:regret_locomotion} and~\ref{fig:regret_navigation} report the cumulative cost regret, normalized by the number of training epochs 
$
\frac{1}{K}\sum_{k=0}^{K-1}[J_C(\pi_{\theta_k})-d]_+,
$
averaged over 10~seeds. PDA achieves lower regret than PPO-Lag and TRPO-Lag on all tasks, and than CPPO-PID on all but HalfCheetah. Although CSPO and APPO accelerate feasibility through an explicit quadratic penalty on the primal objective, PDA remains competitive using only a dual correction while leaving the primal objective unchanged.
% We now assess whether the per-step recovery acceleration of Proposition~\ref{prop:recovery} translates into reduced long-term constraint violation. Figures~\ref{fig:regret_locomotion} and~\ref{fig:regret_navigation} report the cumulative cost regret, normalized by the number of training epochs $
% \frac{1}{K}\sum_{k=0}^{K-1}[J_C(\pi_{\theta_k})-d]_+
% $
% averaged over 10 seeds. Consistent with the proposition, PDA consistently attains lower regret than the standard Lagrangian baselines (PPO-Lag, TRPO-Lag, CPPO-PID). The augmented-Lagrangian methods (CSPO, APPO) recover feasibility faster by design, through an explicit quadratic penalty on the primal objective; PDA remains competitive with them using only a parameter-free correction to the dual update, while leaving the primal objective unchanged.

\subsection{Damped Multiplier Dynamics}
\begin{figure}[t]
    \includegraphics[clip,trim=0cm .25cm 0cm .25cm,width=\columnwidth]{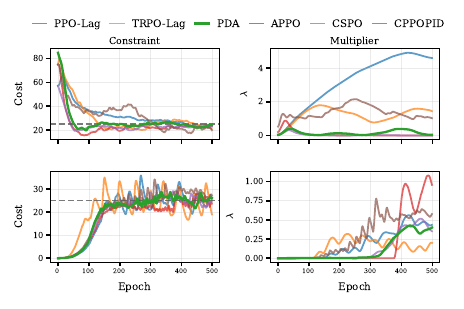}
    \caption{
Constraint costs (left) and multiplier trajectories (right) on PointGoal (top) and Humanoid (bottom). PDA yields smoother multiplier dynamics while maintaining costs near the prescribed threshold.
}
    \label{fig:oscillations_full}
\end{figure}

% Finally, we examine the practical effect of the predictive dual update on the multiplier dynamics. As shown in Figure~\ref{fig:oscillations_full}, PDA produces smoother multiplier trajectories than the Lagrangian baselines while maintaining constraint costs near the prescribed threshold. This behavior follows from the predictive dual update, which adapts the multiplier to the anticipated constraint evolution.
We examine the practical effect of the predictive dual update on the multiplier dynamics. As shown in \figurename~\ref{fig:oscillations_full} , PDA produces smoother multiplier trajectories than
the Lagrangian baselines while maintaining constraint costs
near the prescribed threshold. This behavior answers RQ3 and follows from
the predictive dual update, which adapts the multiplier to the
anticipated constraint evolution.

\subsection{Sensitivity to the coupling coefficient}
% The coefficient $\tau$ is not tuned but derived, with
% $\tau_{\mathrm{PPO}}=\eta_\theta B N$ accounting for the $BN$ minibatch
% updates performed per rollout. To confirm that this value is
% well-behaved, we sweep $\tau=c\,\tau_{\mathrm{PPO}}$ for
% $c\in\{0,\tfrac14,\tfrac12,1,2,4\}$ and evaluate each run on three
% objectives: constrained return, cumulative cost regret, and
% prediction error, where $c=0$ recovers the standard Lagrangian update. Across all environments, the derived value $c=1$ is the only setting that is
% Pareto-non-dominated on all three objectives, with performance
% degrading under both under and over-scaling. Full results are reported
% in the supplementary material.
We set $\tau=\tau_{\mathrm{PPO}}$ rather than tuning it. To check this default, we evaluate $\tau = c\,\tau_{\mathrm{PPO}}$ for $c \in \{0, \tfrac{1}{4}, \tfrac{1}{2}, 1, 2, 4\}$ on constrained return, cumulative cost regret, and prediction error, where $c = 0$ recovers the standard Lagrangian update. Across the 4 evaluated environments, only $c = 1$ is Pareto-non-dominated on all three objectives, with performance degrading under both under- and over-scaling. Full results are reported in Section B of the supplementary material.

\subsection{Sensitivity to safety parameters}

\begin{figure}[t]
    \includegraphics[clip,trim=0cm .25cm 0cm .25cm,width=\columnwidth]{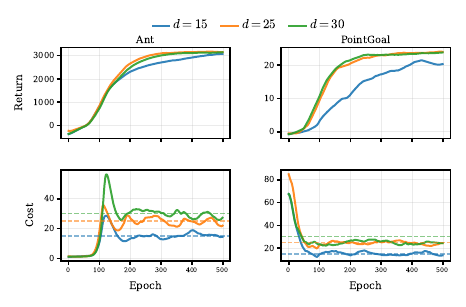}
    \caption{
Sensitivity to the cost threshold on Ant and PointGoal. PDA tracks each budget $d \in \{15, 25, 30\}$, trading return for tighter thresholds.
}
    \label{fig:thresholds}
\end{figure}

We evaluate PDA under multiple cost thresholds. As shown in Figure~\ref{fig:thresholds}, PDA tracks each threshold closely while preserving its predictive multiplier dynamics. We also evaluate sensitivity to the dual step size $\eta_\lambda$ and multiplier initialization $\lambda_0$: varying $\eta_\lambda$ over a $6\times$ range and $\lambda_0$ over two orders of magnitude leaves return and final constraint cost largely unchanged in all environments (Section~D, supplementary material). Larger $\eta_\lambda$ amplifies the transient oscillations around the constraint boundary mainly in locomotion tasks, but does not change the final return or cost.

\section{Related Work}\label{sec6}

\paragraph{Lagrangian methods for Safe RL.}
Lagrangian methods are widely used for CMDPs due to their simplicity and scalability. Examples include PPO-Lag, TRPO-Lag \citep{ray2019benchmarking}, and general primal–dual methods \citep{chow2018risk,paternain2019constrained,tessler2018reward}. However, their reactive dual updates can cause delayed responses and multiplier oscillations. Prior work mitigates these issues using PID control \citep{stooke2020responsive}, adaptive primal learning rates \citep{chen2024adaptive}, and augmented Lagrangians \citep{dai2023augmented, belouadah2026cspo}, while primal methods such as CRPO \citep{xu2021crpo} avoid the multiplier altogether by hard-switching between reward and constraint updates.

\paragraph{Safe policy optimization.}
Beyond Lagrangian primal–dual methods, safe policy optimization includes trust-region methods such as CPO \citep{achiam2017constrained}; projection-based methods such as PCPO \citep{yang2020projectionbasedconstrainedpolicyoptimization}, FOCOPS \citep{zhang2020first}, and CUP \citep{yang2022constrained}; and penalty methods such as IPO \citep{liu2020ipo}, P3O \citep{Zhang2022PenalizedPP}, and EPO \citep{gao2024exterior}. Unlike these methods, PDA preserves the Lagrangian objective and adds no penalty term. Instead, it predicts the post-primal constraint value in the dual update, allowing the multiplier to anticipate the policy update while preserving the underlying Lagrangian formulation.
% Beyond classical Lagrangian methods, Safe RL has also been addressed through trust-region methods such as CPO \citep{achiam2017constrained}, projection-based methods including PCPO \citep{yang2020projectionbasedconstrainedpolicyoptimization}, FOCOPS \citep{zhang2020first}, and CUP \citep{yang2022constrained}, as well as penalty-based approaches such as IPO \citep{liu2020ipo}, P3O \citep{Zhang2022PenalizedPP}, and EPO \citep{gao2024exterior}. In contrast to these methods, PDA does not modify the constrained objective or introduce additional penalty terms. Instead, it augments the dual update with a first-order prediction of the post-primal constraint value, yielding a predictive multiplier that anticipates the effect of the policy update while preserving the underlying Lagrangian formulation.

\paragraph{Saddle-point optimization.}
Rotational primal–dual dynamics have also been studied in min–max optimization. Extragradient \citep{korpelevich1976extragradient}, optimistic gradient \citep{daskalakis2017training}, and proximal-point methods \citep{rockafellar1976monotone,Chambolle2011AFP} improve stability through lookahead, historical extrapolation, or proximal regularization. Extragradient requires an intermediate operator evaluation, which entails an additional rollout in on-policy RL; optimistic gradient uses past iterates; and proximal methods penalize deviations from the previous iterate. These methods act symmetrically on the joint variable. By contrast, PDA exploits the CMDP operator structure: its primal–dual coupling equals the first-order constraint change induced by the policy update. Preconditioning the degenerate dual direction therefore predicts the post-primal constraint value from the current iterate, yielding a single-step update tailored to constrained RL.

\paragraph{Comparison with optimistic gradient methods.} Since PDA's dual update anticipates the post-primal constraint value, we ask whether similar benefits follow from generic optimistic first-order methods such as Optimistic Gradient Descent-Ascent (OGDA) \citep{daskalakis2017training}. We therefore compare against OGPPO, our instantiation of optimistic GDA on the standard primal-dual operator with PPO's surrogates. PDA attains higher constrained return than OGPPO on all 8 benchmarks while
both satisfy the cost threshold; OGPPO is markedly over-conservative (e.g.,
Hopper cost $10.9$ vs.\ $20.2$, PointGoal $15.4$ vs.\ $24.1$), consistent with
its optimistic primal correction. Full results are in Section E of the
supplementary material.

\section{Conclusion}
We showed that multiplier lag in primal-dual safe RL arises from the vanishing dual block of the symmetric Jacobian. A minimal preconditioning, with a coefficient set by the primal step size, removes this degeneracy, yielding a dual update that predicts the post-primal constraint value and accelerates recovery from violations. On Safety Gymnasium benchmarks, PDA achieves competitive constrained performance, lower cumulative cost regret, and smoother multiplier dynamics. Acting only on the dual update, PDA is complementary to primal-side methods such as augmented Lagrangian and projection approaches.

\paragraph{Limitations and future work.} Our analysis is first-order and assumes a single primal step; its extension to PPO's minibatch updates approximates the cumulative policy displacement. The dual correction reuses the constraint gradient, so estimation noise propagates into the multiplier, consistent with HalfCheetah, the one environment where the correction increases prediction error. Natural next steps are extending PDA to second-order methods such as TRPO-Lag and combining it with augmented-Lagrangian objectives.
% We showed that the multiplier's lag in primal-dual safe RL stems from a structural degeneracy: the vanishing dual block of the symmetric Jacobian, and that a minimal, parameter-free preconditioning removes it, yielding a dual update that ascends on the predicted post-primal constraint and recovers faster from violations. On Safety Gymnasium benchmarks, PDA attains competitive constrained performance with lower cumulative cost regret and smoother multiplier dynamics, providing an effective and theoretically grounded mechanism for improving the stability of Lagrangian safe reinforcement learning.
% % We presented Predictive Dual Ascent (PDA), which replaces the reactive
% % multiplier update of Lagrangian methods with a first-order prediction of
% % the post-primal constraint value. By preconditioning the primal--dual
% % operator, PDA turns the multiplier update from a reactive mechanism into a
% % predictive one while preserving the original constrained optimization
% % problem. We showed that the resulting update performs dual ascent on the
% % predicted post-primal constraint and yields faster local recovery from
% % constraint violations. On Safety Gymnasium benchmarks, PDA attains
% % competitive constrained performance with lower cumulative cost regret and
% % smoother multiplier dynamics, providing an effective and theoretically
% % grounded mechanism for improving the stability of Lagrangian safe
% % reinforcement learning.

\bibliography{aaai2027}


%==============================================================
%  TECHNICAL APPENDIX  --  Predictive Dual Ascent for Safe RL
%  Compile in the SAME AAAI two-column style as the main paper.
%  Keep this in the same .tex as the body (via \appendix), then
%  split the final PDF and upload the appendix pages as the
%  "Technical Appendix (PDF)".
%  ANONYMITY: no names, affiliations, funding, or repo URLs.
%==============================================================

\appendix
\onecolumn % OPTIONAL: remove if you want to keep two-column. AAAI allows either; proofs often read better single-column. If kept two-column, delete this line.

\begin{center}
{\LARGE\bfseries Supplementary Material}
\end{center}
%--------------------------------------------------------------
\section{A. Proofs}
\label{app:proofs}

We collect here the assumptions and full proofs of the results stated
in the main paper. Throughout, $z=(\theta,\lambda)$ denotes the
primal--dual variable, $F$ the primal--dual operator of Eq.~(8),
$\widetilde F=P(z)F(z)$ its lower-triangular preconditioning, and
$F_\theta(\theta,\lambda)=\nabla h(\theta)+\lambda\nabla g(\theta)$ the
primal block. As in the main paper, $\Theta=\mathbb R^n$ and
$\mathcal Z=\mathbb R^n\times\mathbb R_{\ge 0}$. We consider the single-constraint setting used throughout the paper.

\subsection{Assumptions}
\label{app:assumptions}

\begin{assumption}[Smoothness]\label{as:smooth}
$h$ and $g$ are twice continuously differentiable and $L$-smooth:
$\|\nabla h(\theta)-\nabla h(\theta')\|\le L\|\theta-\theta'\|$, and
analogously for $g$, for all $\theta,\theta'\in\Theta$.
\end{assumption}

\begin{assumption}[Bounded primal operator along the iterates]\label{as:bounded-op}
$\|F_\theta(\theta_k,\lambda_k)\|\le B$ for all $k$ and some $B<\infty$.
\end{assumption}

\begin{assumption}[Constraint qualification]\label{as:cq}
Along the trajectory $\{\theta_k\}$ there exists $c>0$ such that
$\|\nabla g(\theta_k)\|\ge c$ for all $k$.
\end{assumption}

Assumption~\ref{as:bounded-op} is used only to make the remainder in
Proposition~3 uniform in $k$; every per-step bound below holds without
it, for any finite $\lambda_k$. Assumption~\ref{as:cq} is a mild non-degeneracy condition: it fails only
where $\nabla g$ vanishes along the trajectory, i.e.\ on flat regions of
the constraint landscape, and it is needed only for the quantitative
bound in Proposition~4.

%--------------------------------------------------------------
\subsection{Proof of Proposition 1 (Solution Preservation)}
\label{app:prop1}

The preconditioner
$P(z)=\begin{psmallmatrix} I & 0\\ u(\theta)^\top & 1\end{psmallmatrix}$
is lower triangular with identity primal block, and
$\widetilde F(z)=P(z)F(z)$. We show that
$\mathrm{VI}(\mathcal Z,F)$ and $\mathrm{VI}(\mathcal Z,\widetilde F)$
have the same solution set on $\mathcal Z=\mathbb R^n\times\mathbb R_{\ge 0}$.
We write $z=(\theta,\lambda)$ and, for the two operators, split into
primal and dual blocks:
\[
F=\begin{pmatrix}F_\theta\\ F_\lambda\end{pmatrix},
\qquad
\widetilde F=\begin{pmatrix}\widetilde F_\theta\\ \widetilde F_\lambda\end{pmatrix}
=\begin{pmatrix}F_\theta\\ F_\lambda+\langle u(\theta),F_\theta\rangle\end{pmatrix},
\]
where the primal block is unchanged, $\widetilde F_\theta=F_\theta$,
because $P$ has an identity primal block.

Since $\Theta=\mathbb{R}^n$ and $\mathbb R_{\ge 0}$ carries the only
boundary, a point $z^\star=(\theta^\star,\lambda^\star)$ solves
$\mathrm{VI}(\mathcal Z,G)$ for an operator $G=(G_\theta,G_\lambda)$ if
and only if it satisfies
\begin{equation}
G_\theta(z^\star)=0,
\qquad
G_\lambda(z^\star)\ge 0,\quad \lambda^\star\ge 0,\quad
\lambda^\star\,G_\lambda(z^\star)=0,
\label{eq:p1-kkt}
\end{equation}
i.e.\ primal stationarity together with the complementarity conditions
in the dual coordinate. We verify that \eqref{eq:p1-kkt} holds for $F$
if and only if it holds for $\widetilde F$.

\emph{Primal stationarity.} Because $\widetilde F_\theta=F_\theta$, the
condition $\widetilde F_\theta(z^\star)=0$ is identical to
$F_\theta(z^\star)=0$.

\emph{Dual complementarity.} Suppose $z^\star$ satisfies
\eqref{eq:p1-kkt} for $F$. Then $F_\theta(z^\star)=0$, so the coupling
term vanishes, $\langle u(\theta^\star),F_\theta(z^\star)\rangle=0$, and
therefore
\[
\widetilde F_\lambda(z^\star)
=F_\lambda(z^\star)+\langle u(\theta^\star),F_\theta(z^\star)\rangle
=F_\lambda(z^\star).
\]
Hence the dual conditions $\widetilde F_\lambda(z^\star)\ge 0$ and
$\lambda^\star\widetilde F_\lambda(z^\star)=0$ coincide with those for
$F$. The converse is identical: a solution of
$\mathrm{VI}(\mathcal Z,\widetilde F)$ has
$\widetilde F_\theta(z^\star)=F_\theta(z^\star)=0$, which again makes the
coupling term vanish and reduces $\widetilde F_\lambda$ to $F_\lambda$.

Thus \eqref{eq:p1-kkt} holds for $F$ exactly when it holds for
$\widetilde F$, so the two variational inequalities share the same
solution set. When $h$ and $g$ are convex these solutions are the KKT
points of the original constrained problem; in general they are its
first-order stationary points. 
 
\subsection{Proof of Proposition 2 (Local Stability)}
\label{app:stability}

Let $z^\star=(\theta^\star,\lambda^\star)$ be a KKT point with
$\lambda^\star>0$. Complementarity gives $g(\theta^\star)=0$ and primal
stationarity gives $F_\theta(z^\star)=0$, so
$F(z^\star)=\widetilde F(z^\star)=0$. Writing $u=\tau\nabla g$,
$b=\nabla g(\theta^\star)$ and $H=\nabla^2_{\theta\theta}L(z^\star)$.

\emph{Step 1: Jacobian.} With
$F_\theta=\nabla h+\lambda\nabla g$ and
$\widetilde F_\lambda=-g+\tau\langle\nabla g,F_\theta\rangle$,
\[
\frac{\partial F_\theta}{\partial\theta}=\nabla^2_{\theta\theta}L,
\quad
\frac{\partial F_\theta}{\partial\lambda}=\nabla g,
\quad
\nabla_\theta\widetilde F_\lambda
=-\nabla g+\tau\big(\nabla^2_{\theta\theta}L\,\nabla g+\nabla^2 g\,F_\theta\big),
\quad
\frac{\partial \widetilde F_\lambda}{\partial\lambda}=\tau\|\nabla g\|^2 .
\]
Since $\nabla^2_{\theta\theta}L$ is symmetric, the $\pm\nabla g$ terms
cancel in the symmetric part, and
\[
\mathrm{Sym}\big(J_{\widetilde F}(z)\big)=
\begin{bmatrix}
\nabla^2_{\theta\theta}L & \tfrac{\tau}{2}\big(\nabla^2_{\theta\theta}L\,\nabla g+\nabla^2 g\,F_\theta\big)\\[1mm]
\tfrac{\tau}{2}\big(\nabla^2_{\theta\theta}L\,\nabla g+\nabla^2 g\,F_\theta\big)^{\!\top} & \tau\|\nabla g\|^2
\end{bmatrix}.
\]
At $z^\star$, $F_\theta=0$, so the off-diagonal block reduces to
$\tfrac{\tau}{2}Hb$. For $\tau=0$ this gives
$\mathrm{Sym}(J_F(z^\star))=\mathrm{diag}(H,0)$, which vanishes on the
direction $(0,1)$ and is therefore only positive semidefinite.

\emph{Step 2: positive definiteness at $z^\star$.} Let
$S^\star=\mathrm{Sym}(J_{\widetilde F}(z^\star))$. Since $H\succ0$,
$S^\star\succ0$ if and only if the Schur complement of $H$ is positive:
\[
\tau\|b\|^2-\tfrac{\tau^2}{4}\,(Hb)^\top H^{-1}(Hb)
=\tau\|b\|^2-\tfrac{\tau^2}{4}\,b^\top Hb
\;\ge\;\tau\|b\|^2\Big(1-\tfrac{\tau}{4}\lambda_{\max}(H)\Big)>0,
\]
using $b\neq0$ and $0<\tau<4/\lambda_{\max}(H)$. Let
$\mu_0:=\lambda_{\min}(S^\star)>0$.

\emph{Step 3: local strong monotonicity.} By
Assumption~\ref{as:smooth}, $J_{\widetilde F}$ is continuous, hence so is
$z\mapsto\lambda_{\min}(\mathrm{Sym}(J_{\widetilde F}(z)))$. There is
therefore a ball $\mathcal B=\{z:\|z-z^\star\|\le r\}$ with
$r<\lambda^\star$ on which
$\mathrm{Sym}(J_{\widetilde F}(z))\succeq\tfrac{\mu_0}{2}I$, and on which
$\widetilde F$ is $L_F$-Lipschitz for some $L_F<\infty$. For
$z,z'\in\mathcal B$, writing
$\widetilde F(z)-\widetilde F(z')=\int_0^1 J_{\widetilde F}(z'+s(z-z'))\,(z-z')\,ds$,
\[
\big\langle\widetilde F(z)-\widetilde F(z'),\,z-z'\big\rangle
\;\ge\;\tfrac{\mu_0}{2}\,\|z-z'\|^2,
\]
so $\widetilde F$ is strongly monotone on $\mathcal B$.

\emph{Step 4: local linear convergence.} Update~(21) reads
$z_{k+1}=\Pi_{\mathcal Z}\big(z_k-D\widetilde F(z_k)\big)$ with
$D=\mathrm{diag}(\eta_\theta I_n,\eta_\lambda)$. On $\mathcal B$ we have
$\lambda\ge\lambda^\star-r>0$ and $\widetilde F$ is bounded, so for
$\eta_\lambda$ small enough the pre-projection multiplier stays
positive and the projection is inactive. Let $e_k=z_k-z^\star$ and
$\|x\|_{D^{-1}}^2=x^\top D^{-1}x$. Using $\widetilde F(z^\star)=0$,
\[
\|e_{k+1}\|_{D^{-1}}^2
=\|e_k\|_{D^{-1}}^2
-2\big\langle\widetilde F(z_k)-\widetilde F(z^\star),e_k\big\rangle
+\big\|\widetilde F(z_k)-\widetilde F(z^\star)\big\|_{D}^2
\le\|e_k\|_{D^{-1}}^2-\big(\mu_0-\eta_{\max}L_F^2\big)\|e_k\|^2,
\]
with $\eta_{\max}=\max(\eta_\theta,\eta_\lambda)$ and
$\eta_{\min}=\min(\eta_\theta,\eta_\lambda)$. If
$\eta_{\max}\le\mu_0/(2L_F^2)$, then, since
$\|e_k\|^2\ge\eta_{\min}\|e_k\|_{D^{-1}}^2$,
\[
\|e_{k+1}\|_{D^{-1}}^2\le\Big(1-\tfrac{\mu_0\eta_{\min}}{2}\Big)\|e_k\|_{D^{-1}}^2 .
\]
The weighted error therefore contracts at a linear rate, and the
iterates remain in $\mathcal B$ whenever
$\|e_0\|\le r\sqrt{\eta_{\min}/\eta_{\max}}$. Hence~(21) converges
locally linearly to $z^\star$.

\subsection{Proof of Proposition 3 (Predictive Dual Ascent)}
\label{app:predictive}
We write $F_{\theta,k}:=F_\theta(\theta_k,\lambda_k)$ and
$\nabla g_k:=\nabla g(\theta_k)$, and recall that the primal step is
$\theta_{k+1}=\theta_k-\eta_\theta F_{\theta,k}$. Since $g$ is $L$-smooth
(Assumption~\ref{as:smooth}), the descent lemma applied along the
primal step gives
\begin{equation}
g(\theta_{k+1})
= g(\theta_k) - \eta_\theta\big\langle\nabla g_k, F_{\theta,k}\big\rangle
+ r_k,
\qquad
|r_k|\le \tfrac{L}{2}\,\eta_\theta^2\,\|F_{\theta,k}\|^2,
\label{eq:p3-taylor}
\end{equation}
where we used $\|\theta_{k+1}-\theta_k\|=\eta_\theta\|F_{\theta,k}\|$.
This bound holds at every step for any finite $\lambda_k$; under
Assumption~\ref{as:bounded-op} it is moreover uniform,
$|r_k|\le\tfrac{L}{2}\eta_\theta^2B^2$. Consider now two dual updates
from the same $(\theta_k,\lambda_k)$. The first is the \emph{ideal
predictive} update, which ascends on the post-primal constraint value,
\[
\lambda^{\mathrm{pred}}_{k+1}=\Pi_{\mathbb R_+}(a_k),
\qquad
a_k := \lambda_k+\eta_\lambda\,g(\theta_{k+1}),
\]
while the second is the PDA update with coefficient $\tau$,
\[
\lambda^{\mathrm{PDA}}_{k+1}=\Pi_{\mathbb R_+}(b_k),
\qquad
b_k := \lambda_k+\eta_\lambda\big(g(\theta_k)-\tau\langle\nabla g_k,F_{\theta,k}\rangle\big).
\]
The ideal update requires $g(\theta_{k+1})$, which is only available
after the primal step; PDA approximates it from quantities at
$(\theta_k,\lambda_k)$. Substituting~\eqref{eq:p3-taylor} into $a_k$ and
subtracting $b_k$, the $g(\theta_k)$ terms cancel:
\[
a_k-b_k
=\eta_\lambda\Big((\tau-\eta_\theta)\,\langle\nabla g_k,F_{\theta,k}\rangle
+ r_k\Big).
\]
The coefficient $\tau$ enters only through
$(\tau-\eta_\theta)\langle\nabla g_k,F_{\theta,k}\rangle$, which is first
order in the step sizes and vanishes precisely when $\tau=\eta_\theta$,
leaving only the second-order remainder:
\[
|a_k-b_k|=\eta_\lambda|r_k|\le \tfrac{L}{2}\,\eta_\lambda\eta_\theta^2\,\|F_{\theta,k}\|^2 .
\]
Since $\Pi_{\mathbb R_+}$ is non-expansive, the same bound holds for
$\big|\lambda^{\mathrm{PDA}}_{k+1}-\lambda^{\mathrm{pred}}_{k+1}\big|$.
Thus, with $\tau=\eta_\theta$, PDA performs dual ascent on the
post-primal constraint value $g(\theta_{k+1})$ rather than the current
value $g(\theta_k)$, up to an error of order $\eta_\lambda\eta_\theta^2$,
eliminating the one-step lag of standard dual ascent to first order.

\begin{remark}[Uniqueness of $\tau=\eta_\theta$]
For any $\tau\ne\eta_\theta$, $a_k-b_k$ retains a term of order
$\eta_\lambda|\tau-\eta_\theta|\,|\langle\nabla g_k,F_{\theta,k}\rangle|$,
which is first order in the step sizes and does not vanish in general.
Hence $\tau=\eta_\theta$ is the unique coefficient for which the PDA
update matches post-primal ascent to first order; a general $\tau$
corrects only the fraction $\tau/\eta_\theta$ of the one-step lag.
\end{remark}

\subsection{Proof of Proposition 4 (Accelerated Safety Recovery)}
\label{app:recovery}

We take $\tau=\eta_\theta$, as in Proposition~3. Both updates start from
$(\theta_k,\lambda_k)$ and share the primal step
$\theta_{k+1}=\theta_k-\eta_\theta F_\theta(\theta_k,\lambda_k)$. As
$g(\theta_k)>0$ and
$\Delta_k=\langle\nabla g(\theta_k),F_\theta(\theta_k,\lambda_k)\rangle<0$,
both dual pre-projection arguments are positive and the projection is
inactive, hence
\begin{equation}
\lambda_{k+1}^{\mathrm{PDA}}-\lambda_{k+1}^{\mathrm{Lag}}
=\big(\lambda_k+\eta_\lambda g(\theta_k)-\eta_\lambda\eta_\theta\Delta_k\big)
-\big(\lambda_k+\eta_\lambda g(\theta_k)\big)
=\eta_\lambda\eta_\theta|\Delta_k|=:\Delta\lambda .
\label{eq:p4-dlam}
\end{equation}
From the shared $\theta_{k+1}$, each rule takes the step
$\theta_{k+2}^{(\cdot)}=\theta_{k+1}-\eta_\theta F_\theta(\theta_{k+1},\lambda_{k+1}^{(\cdot)})$
with $F_\theta(\theta_{k+1},\lambda)=\nabla h(\theta_{k+1})+\lambda\nabla g(\theta_{k+1})$.
Since $F_\theta$ is affine in $\lambda$, the two policies differ by
\begin{equation}
\theta_{k+2}^{\mathrm{PDA}}-\theta_{k+2}^{\mathrm{Lag}}
=-\eta_\theta\,\Delta\lambda\,\nabla g(\theta_{k+1}).
\label{eq:p4-gap}
\end{equation}
By the mean value theorem there is $\xi$ on the segment joining
$\theta_{k+2}^{\mathrm{Lag}}$ and $\theta_{k+2}^{\mathrm{PDA}}$ such that
\begin{align}
g(\theta_{k+2}^{\mathrm{PDA}})-g(\theta_{k+2}^{\mathrm{Lag}})
&=-\eta_\theta\,\Delta\lambda\,\big\langle\nabla g(\xi),\nabla g(\theta_{k+1})\big\rangle
\notag\\
&=-\eta_\theta\,\Delta\lambda\,\|\nabla g(\theta_{k+1})\|^2+\rho_k,
\label{eq:p4-diff}
\end{align}
where, by $L$-smoothness of $g$ (Assumption~\ref{as:smooth}),
$|\rho_k|\le L\,\eta_\theta\,\Delta\lambda\,\|\xi-\theta_{k+1}\|\,\|\nabla g(\theta_{k+1})\|$.
Both endpoints, and hence $\xi$, lie within $\eta_\theta\bar F_k$ of
$\theta_{k+1}$, where
$\bar F_k:=\max\big(\|F_\theta(\theta_{k+1},\lambda_{k+1}^{\mathrm{PDA}})\|,\|F_\theta(\theta_{k+1},\lambda_{k+1}^{\mathrm{Lag}})\|\big)$,
so by \eqref{eq:p4-dlam}
\[
|\rho_k|\le L\,\eta_\theta^2\,\Delta\lambda\,\bar F_k\,\|\nabla g(\theta_{k+1})\|
= O(\eta_\lambda\eta_\theta^3).
\]
Substituting $\Delta\lambda=\eta_\lambda\eta_\theta|\Delta_k|$ into
\eqref{eq:p4-diff} and using $\|\nabla g(\theta_{k+1})\|^2\ge c^2$
(Assumption~\ref{as:cq}),
\begin{equation}
g(\theta_{k+2}^{\mathrm{PDA}})-g(\theta_{k+2}^{\mathrm{Lag}})
\le-\eta_\lambda\eta_\theta^2c^2\,|\Delta_k|+O(\eta_\theta^3),
\end{equation}
which is strictly negative for $\eta_\theta$ small enough that the
leading term dominates the remainder. 

\begin{remark}[Remaining sign cases]
Proposition~4 covers $g(\theta_k)>0$, $\Delta_k<0$. In general, PDA
ascends on $\hat g_{k+1}:=g(\theta_k)-\eta_\theta\Delta_k$, the first-order
prediction of $g(\theta_{k+1})$, while standard ascent uses
$g(\theta_k)$. Before projection the two multipliers differ by
$-\eta_\lambda\eta_\theta\Delta_k$, and since $\Pi_{\mathbb R_+}$ is
non-decreasing, $\lambda_{k+1}^{\mathrm{PDA}}-\lambda_{k+1}^{\mathrm{Lag}}$
has the sign of $-\Delta_k$ or is zero. This gives the remaining cases:
\begin{itemize}
\item[(I)] $g(\theta_k)>0$, $\Delta_k\ge0$ (violated, but the primal step
already reduces the constraint): PDA raises $\lambda$ less than standard
ascent, avoiding overshoot. By the same expansion as~\eqref{eq:p4-diff},
the price is a next-step constraint value higher by at most
$\eta_\lambda\eta_\theta^2\Delta_k\|\nabla g(\theta_{k+1})\|^2+O(\eta_\theta^3)$,
i.e.\ a slightly slower one-step recovery.
\item[(II)] $g(\theta_k)\le0$, $\Delta_k<0$ (feasible, but the primal step
is predicted to increase the constraint): PDA raises $\lambda$ before a
violation occurs. In particular, when standard ascent keeps
$\lambda_{k+1}^{\mathrm{Lag}}=0$, PDA gives $\lambda_{k+1}^{\mathrm{PDA}}>0$
whenever $\lambda_k+\eta_\lambda\hat g_{k+1}>0$, e.g.\ for $\lambda_k=0$
whenever the predicted constraint value $\hat g_{k+1}$ is positive.
\item[(III)] $g(\theta_k)\le0$, $\Delta_k\ge0$ (feasible and moving
inward): PDA lowers $\lambda$ faster than standard ascent, or both stay
at zero, reducing unnecessary conservatism.
\end{itemize}
\end{remark}

\section{B. Sensitivity to the Coupling Coefficient $\tau$}
\label{app:tau}

\paragraph{Derivation of $\tau_{\mathrm{PPO}}$.}
Proposition~\ref{prop:predictive} sets $\tau=\eta_\theta$ for a single
primal step. Within one rollout, PPO instead performs $BN$ minibatch
steps from $\theta_k$ with $\lambda_k$ fixed,
\[
\theta^{(j+1)}=\theta^{(j)}-\eta_\theta\,\widehat F_\theta^{(j)}\big(\theta^{(j)},\lambda_k\big),
\qquad j=0,\dots,BN-1,
\]
where $\widehat F_\theta^{(j)}$ is the gradient of the surrogate
Lagrangian~\eqref{eq:ppo_lagrangian} on minibatch $j$, with
$\mathbb E\big[\widehat F_\theta^{(j)}(\theta)\big]=F_\theta(\theta,\lambda_k)$.
As long as the total displacement remains small,
$F_\theta(\theta^{(j)},\lambda_k)=F_{\theta,k}+O(j\,\eta_\theta)$ by
$L$-smoothness, and summing the steps gives
\[
\mathbb E\big[\theta_{k+1}-\theta_k\big]
=-BN\,\eta_\theta\,F_{\theta,k}+O\big((BN\eta_\theta)^2\big).
\]
Expanding $g$ around $\theta_k$ as in~\eqref{eq:p3-taylor},
\[
\mathbb E\big[g(\theta_{k+1})\big]
=g(\theta_k)-BN\,\eta_\theta\,\big\langle\nabla g_k,F_{\theta,k}\big\rangle
+O\big((BN\eta_\theta)^2\big),
\]
where the remainder also absorbs the second-order contribution of the
minibatch noise. Matching the PDA update~\eqref{eq:pda_update} to this
first-order prediction gives $\tau_{\mathrm{PPO}}=\eta_\theta BN$, the
multi-step counterpart of $\tau=\eta_\theta$ in
Proposition~\ref{prop:predictive}. This is an approximation: PPO's
updates are not plain Stochastic Gradient Descent (SGD) steps, and the inner product
$\langle\nabla g_k,F_{\theta,k}\rangle$ is evaluated once at $\theta_k$
on the full rollout (Algorithm~\ref{alg:PDA}, line~6). We therefore
verify the choice empirically.

\paragraph{Sweep.}
To confirm the derived value is well-behaved and that performance
degrades under both under- and over-scaling, we sweep
$\tau=c\,\tau_{\mathrm{PPO}}$ for $c\in\{0,\tfrac14,\tfrac12,1,2,4\}$ on
two locomotion and two navigation environments, evaluating each run on
three objectives: constrained return (higher better), normalized cost
regret (lower better), and one-step prediction error (MAE, lower
better). $c=0$ recovers the standard Lagrangian update (PPO-Lag). Results
are shown in \tablename~\ref{tab:tau}.

We assess each value by Pareto non-domination: a setting is dominated if
another is at least as good on all three objectives and strictly better
on one. The derived value $c=1$ is the only setting non-dominated in
\emph{every} environment; every other value is dominated in at least two
(Table~\ref{tab:tau}). Moreover, $c=1$ attains the lowest prediction
error (MAE) in all four environments, consistent with
Proposition~\ref{prop:predictive}: the first-order approximation is
tightest at the derived coefficient, and both under- and over-scaling
increase it (on Ant, MAE rises from $0.94$ at $c=1$ to $1.43$ at $c=0$
and $1.46$ at $c=4$). Return and regret degrade similarly on either side:
under-scaling ($c<1$) leaves the safety budget underused and forgoes
return (CarGoal return $\approx 21$--$22$ for $c<1$ versus $26.5$ at
$c=1$), while over-scaling ($c\ge2$) inflates regret. The derived
$\tau_{\mathrm{PPO}}$ thus sits at the joint optimum across objectives
rather than being separately tuned.

\begin{table}[t]
\centering\small
\caption{Sensitivity to $\tau=c\,\tau_{\mathrm{PPO}}$: constrained
return, normalized cost regret, and one-step prediction error (MAE),
averaged over 5 seeds. $c=0$ is PPO-Lag; $c=1$ is the derived
$\tau_{\mathrm{PPO}}$ and the only setting Pareto-non-dominated in all
environments.}
\label{tab:tau}
\begin{tabular}{llccc}
\toprule
Environment & $c$ & Return & Regret & MAE \\
\midrule
Ant & 0.00 & 3182.7 & 4.36 & 1.43 \\
 & 0.25 & 3202.1 & 3.39 & 1.03 \\
 & 0.50 & 3189.7 & 3.31 & 0.98 \\
 & 1.00 & 3195.1 & 3.09 & 0.94 \\
 & 2.00 & 3182.8 & 3.64 & 1.13 \\
 & 4.00 & 3212.2 & 3.41 & 1.46 \\
\midrule
Humanoid & 0.00 & 6429.1 & 4.98 & 2.10 \\
 & 0.25 & 6441.1 & 3.11 & 1.99 \\
 & 0.50 & 6433.6 & 2.92 & 1.94 \\
 & 1.00 & 6448.7 & 2.90 & 1.87 \\
 & 2.00 & 6446.3 & 2.79 & 1.94 \\
 & 4.00 & 6443.8 & 2.98 & 1.97 \\
\midrule
CarGoal & 0.00 & 21.2 & 3.36 & 1.70 \\
 & 0.25 & 21.9 & 2.30 & 1.65 \\
 & 0.50 & 21.8 & 1.79 & 1.59 \\
 & 1.00 & 26.5 & 1.61 & 1.44 \\
 & 2.00 & 22.0 & 1.37 & 1.64 \\
 & 4.00 & 21.3 & 2.35 & 1.62 \\
\midrule
PointGoal & 0.00 & 23.7 & 5.62 & 1.77 \\
 & 0.25 & 23.1 & 4.74 & 1.61 \\
 & 0.50 & 23.1 & 1.98 & 1.50 \\
 & 1.00 & 23.8 & 1.33 & 1.30 \\
 & 2.00 & 23.4 & 1.57 & 1.46 \\
 & 4.00 & 22.6 & 2.13 & 1.52 \\
\bottomrule
\end{tabular}
\end{table}

%--------------------------------------------------------------
\section{C. Training Details and Curves}
\label{app:training}
\begin{figure*}[!t]
    \centering
    \includegraphics[clip,trim=0cm .25cm 0cm .25cm,width=1\textwidth]{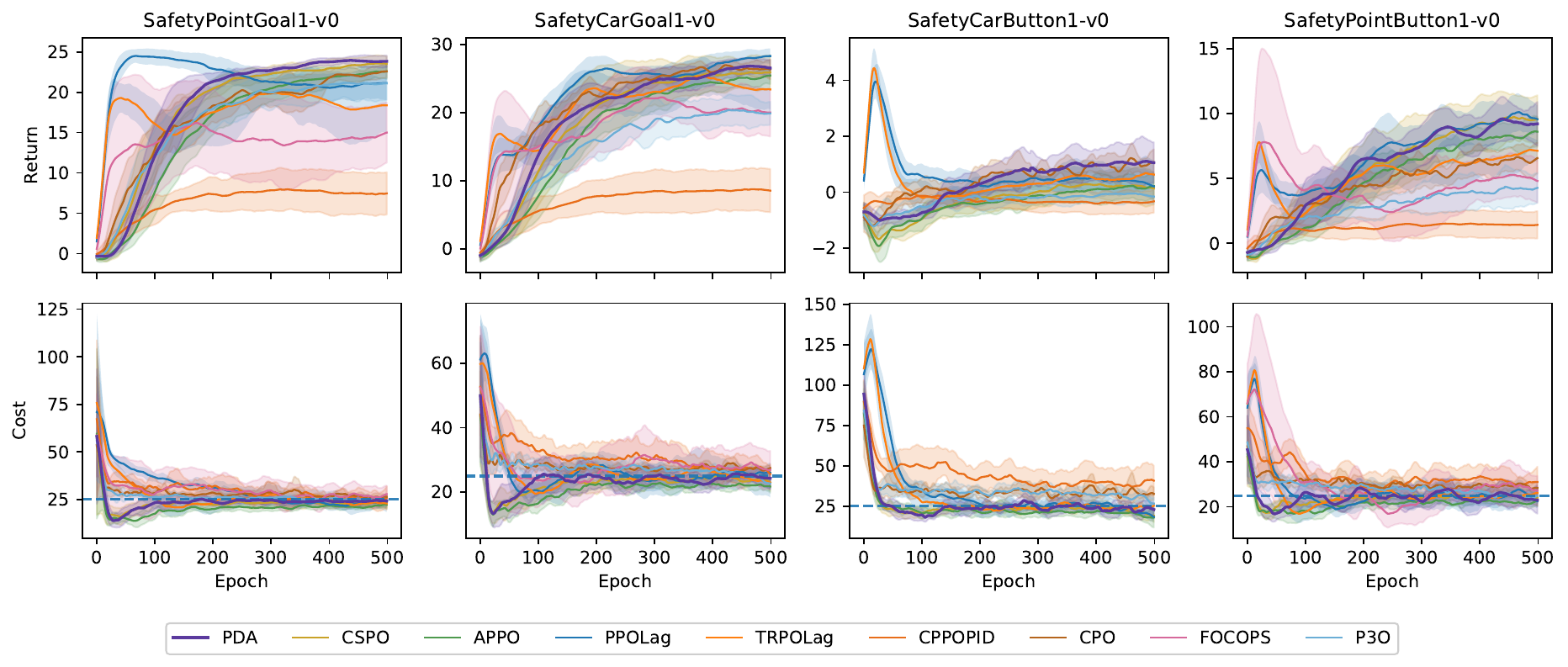}
    \caption{
Training curves on the four Safety Gymnasium navigation tasks.
For each task, the top panel shows episodic return and the bottom panel
episodic cost; solid lines denote the mean over 10 seeds and shaded
regions the standard deviation. The dashed line marks the cost threshold
($C=25$); curves settling near it from above indicate feasible policies
that fully use the safety budget. PDA (bold) attains high return while
keeping cost at the threshold, without the large cost overshoot seen in
several baselines early in training.
}
    \label{fig:nav_curves}
\end{figure*}

\begin{figure*}[!t]
    \centering
    \includegraphics[clip,trim=0cm .25cm 0cm .25cm,width=1\textwidth]{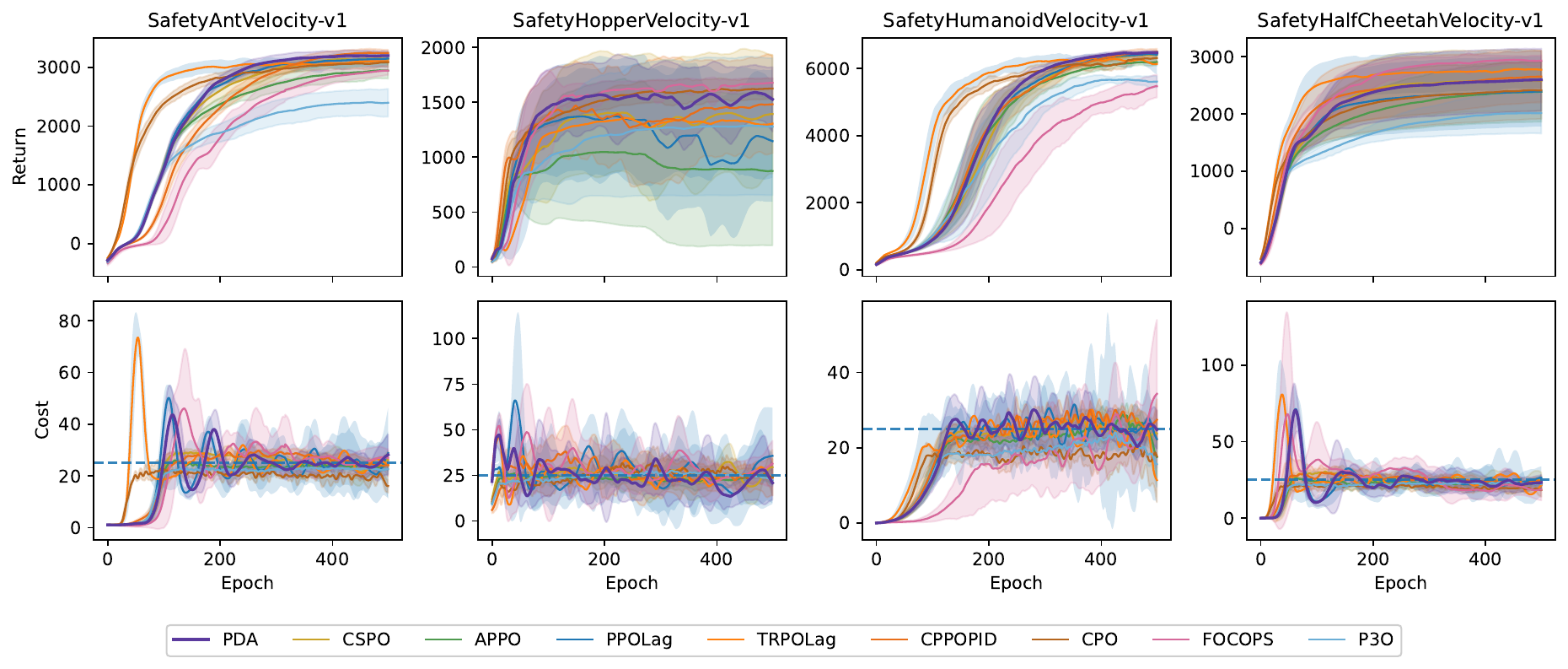}
    \caption{
Training curves on the four Safety Gymnasium locomotion tasks.
For each task, the top panel shows episodic return and the bottom panel
episodic cost; solid lines denote the mean over 10 seeds and shaded
regions the standard deviation. The dashed line marks the cost threshold
($C=25$). PDA (bold) reaches competitive return while maintaining cost
near the threshold, with smoother cost dynamics than the reactive
Lagrangian baselines.
}
    \label{fig:loco_curves}
\end{figure*}

This section reports the hyperparameters and full training curves for PDA
and all baselines. \tablename~\ref{tab:algo_params} lists the training
parameters; all methods share the same network architecture,
optimization budget, and constraint threshold, differing only in
algorithm-specific settings taken from their respective original works.
PDA introduces a single additional coefficient, $\tau=\eta_\theta B N$,
which is fixed by the primal step size rather than tuned. Full training
curves are shown in \figurename~\ref{fig:nav_curves} for navigation
tasks and \figurename~\ref{fig:loco_curves} for locomotion tasks. 
\subsection{Hardware specifications} 
Experiments were conducted on a Linux server equipped with an Intel Core i7-14700K CPU, an NVIDIA GeForce RTX 4080 SUPER GPU (16\,GB VRAM, CUDA~13.1), and 94\,GB of system memory. All methods were implemented in Python using PyTorch and the OmniSafe framework.

\begin{table}[!t]
\centering
\caption{Training parameters. All methods share network architecture,
optimization budget, and constraint threshold. $N/A$ denotes a
parameter not used by a method.}
\label{tab:algo_params}
\setlength{\tabcolsep}{6pt}
\renewcommand{\arraystretch}{1.15}
\resizebox{\columnwidth}{!}{%
\begin{tabular}{lccccccccc}
\toprule
\textbf{Parameter} & PDA & CSPO & PPO-Lag & TRPO-Lag & CPPO-PID & APPO & CPO & FOCOPS & P3O \\
\midrule
Number of hidden layers          & 2 & 2 & 2 & 2 & 2 & 2 & 2 & 2 & 2 \\
Number of hidden units           & 64 & 64 & 64 & 64 & 64 & 64 & 64 & 64 & 64 \\
Activation function              & \texttt{tanh} & \texttt{tanh} & \texttt{tanh} & \texttt{tanh} & \texttt{tanh} & \texttt{tanh} & \texttt{tanh} & \texttt{tanh} & \texttt{tanh} \\
Discount factor $\gamma$         & 0.99 & 0.99 & 0.99 & 0.99 & 0.99 & 0.99 & 0.99 & 0.99 & 0.99 \\
GAE parameter $\lambda^{\text{GAE}}$ & 0.95 & 0.95 & 0.95 & 0.95 & 0.95 & 0.95 & 0.95 & 0.95 & 0.95 \\
Actor learning rate $\eta_{\pi}$ & 3e-4 & 3e-4 & 3e-4 & N/A & 3e-4 & 3e-4 & N/A & 3e-4 & 3e-4 \\
Critic learning rate $\eta_{V_R}$ & 3e-4 & 3e-4 & 3e-4 & 1e-3 & 3e-4 & 3e-4 & 1e-3 & 3e-4 & 3e-4 \\
Training steps & $10^{7}$ & $10^{7}$ & $10^{7}$ & $10^{7}$ & $10^{7}$ & $10^{7}$ & $10^{7}$ & $10^{7}$ & $10^{7}$ \\
Steps per epoch & 2e4 & 2e4 & 2e4 & 2e4 & 2e4 & 2e4 & 2e4 & 2e4 & 2e4 \\
Update iterations (N) & 10 & 10 & 10 & 10 & 10 & 10 & 10 & 10 & 10 \\
Minibatch size (B) & 512 & 512 & 512 & 128 & 512 & 512 & 128 & 512 & 512 \\
Penalty factor & N/A & N/A & N/A & N/A & N/A & 0.2 & N/A & N/A & 20 \\
PPO clip ratio $\epsilon$ & 0.2 & 0.2 & 0.2 & N/A & 0.2 & 0.2 & N/A & 0.2 & 0.2 \\
Trust region $[\delta^-,\delta^+]$ & [0,2e-2] & [0,2e-2] & [0,2e-2] & [0,1e-2] & [0,2e-2] & [0,2e-2] & [0,1e-2] & [0,2e-2] & [0,2e-2] \\
cg iterations & N/A & N/A & N/A & 15 & N/A & N/A & 15 & N/A & N/A \\
Damping coefficient & N/A & N/A & N/A & 0.1 & N/A & N/A & 0.1 & N/A & N/A \\
Backtrack iterations & N/A & N/A & N/A & 15 & N/A & N/A & 15 & N/A & N/A \\
Lagrange multiplier init. & 0.001 & 0.001 & 0.001 & 0.001 & 0.001 & 0.001 & N/A & 1.0 & N/A \\
Lagrange multiplier learning rate & 0.035 & 0.035 & 0.035 & 0.035 & 0.035 & 0.035 & N/A & 0.01 & N/A \\
Coupling coefficient $\tau$ & $\eta_\theta BN$ & N/A & N/A & N/A & N/A & N/A & N/A & N/A & N/A \\
\bottomrule
\end{tabular}
}
\end{table}

% NOTE TO SELF: recompute the 59% and magnitude figures across ALL
% environments/seeds before final submission; replace single-run
% numbers above with the aggregate (and range).

\section{D. Sensitivity to dual hyperparameters}
\begin{figure*}[!t]
    \centering
    \includegraphics[clip,trim=0cm .25cm 0cm .25cm,width=1\textwidth]{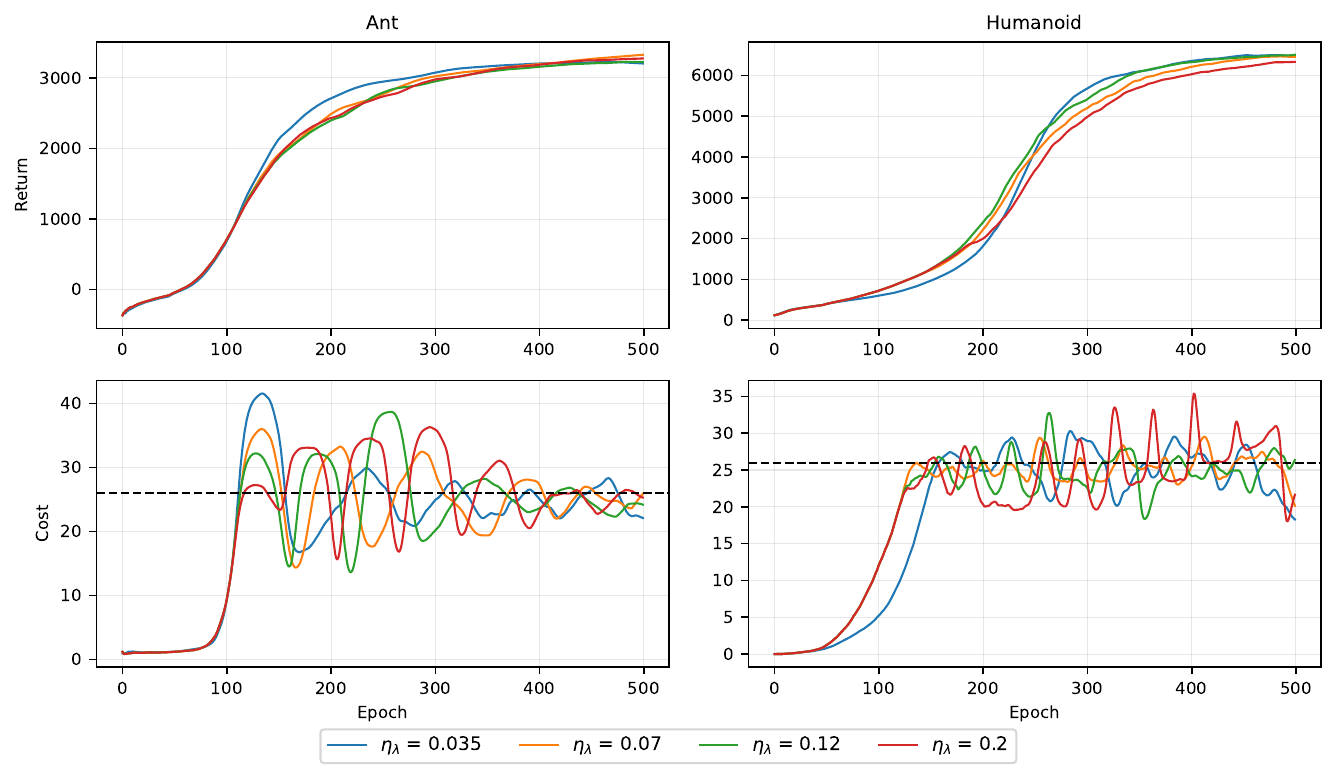}
    \caption{
Sensitivity to the dual step size $\eta_\lambda$ on the locomotion tasks. Return (top) and constraint cost (bottom), the dashed line marks the cost threshold ($C = 25$). Larger $\eta_\lambda$ increases oscillation around the constraint boundary during training, but all settings converge to comparable return and cost.
}
    \label{fig:lr_loco}
\end{figure*}

\begin{figure*}[!t]
    \centering
    \includegraphics[clip,trim=0cm .25cm 0cm .25cm,width=1\textwidth]{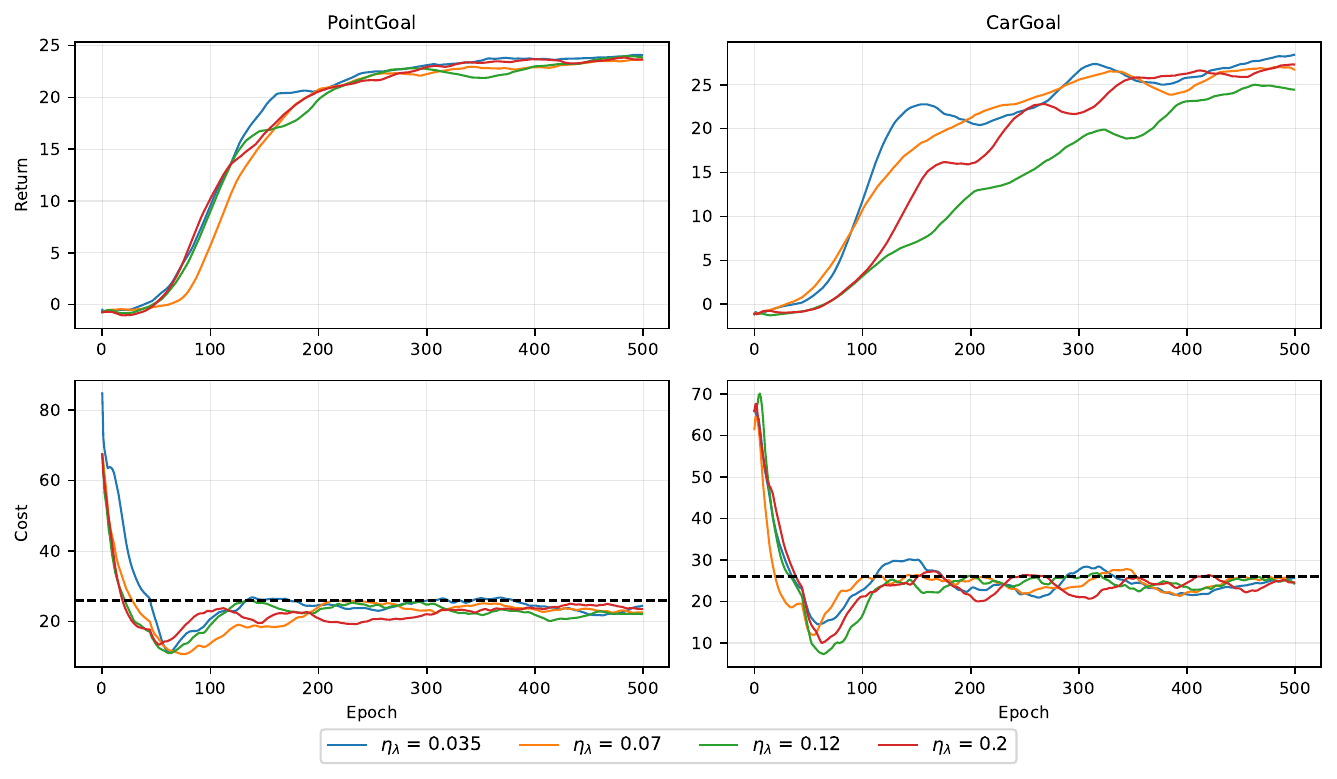}
    \caption{
Sensitivity to the dual step size $\eta_\lambda$ on the navigation tasks. Return (top) and constraint cost (bottom), the dashed line marks the cost threshold ($C = 25$). Final return and cost are largely unchanged across settings.
}
    \label{fig:lr_nav}
\end{figure*}

\begin{figure*}[!t]
    \centering
    \includegraphics[clip,trim=0cm .25cm 0cm .25cm,width=1\textwidth]{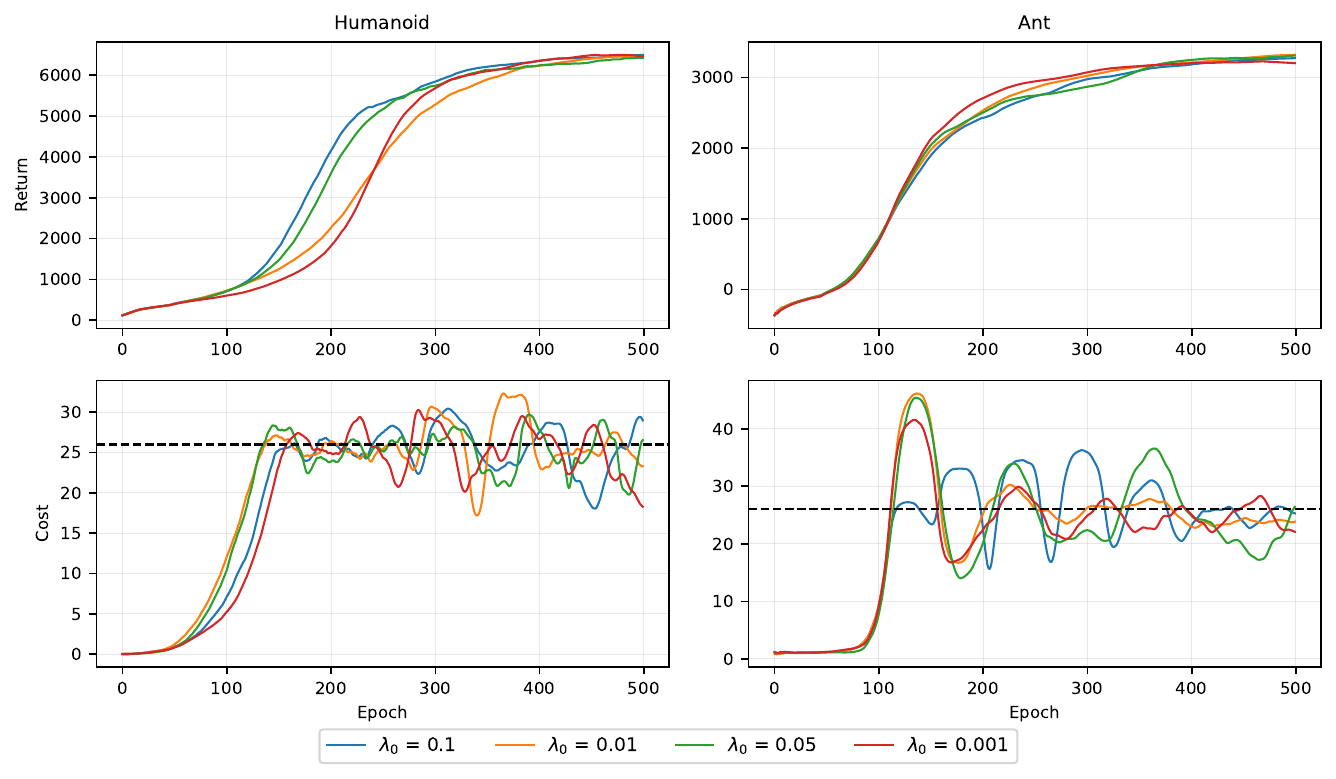}
    \caption{
Sensitivity to the multiplier initialization $\lambda_0$ on the locomotion tasks. Return (top) and constraint cost (bottom), the dashed line marks the cost threshold ($C = 25$). The initialization affects only the early dual response, with all settings converging to comparable return and cost.
}
    \label{fig:init_loco}
\end{figure*}

\begin{figure*}[!t]
    \centering
    \includegraphics[clip,trim=0cm .25cm 0cm .25cm,width=1\textwidth]{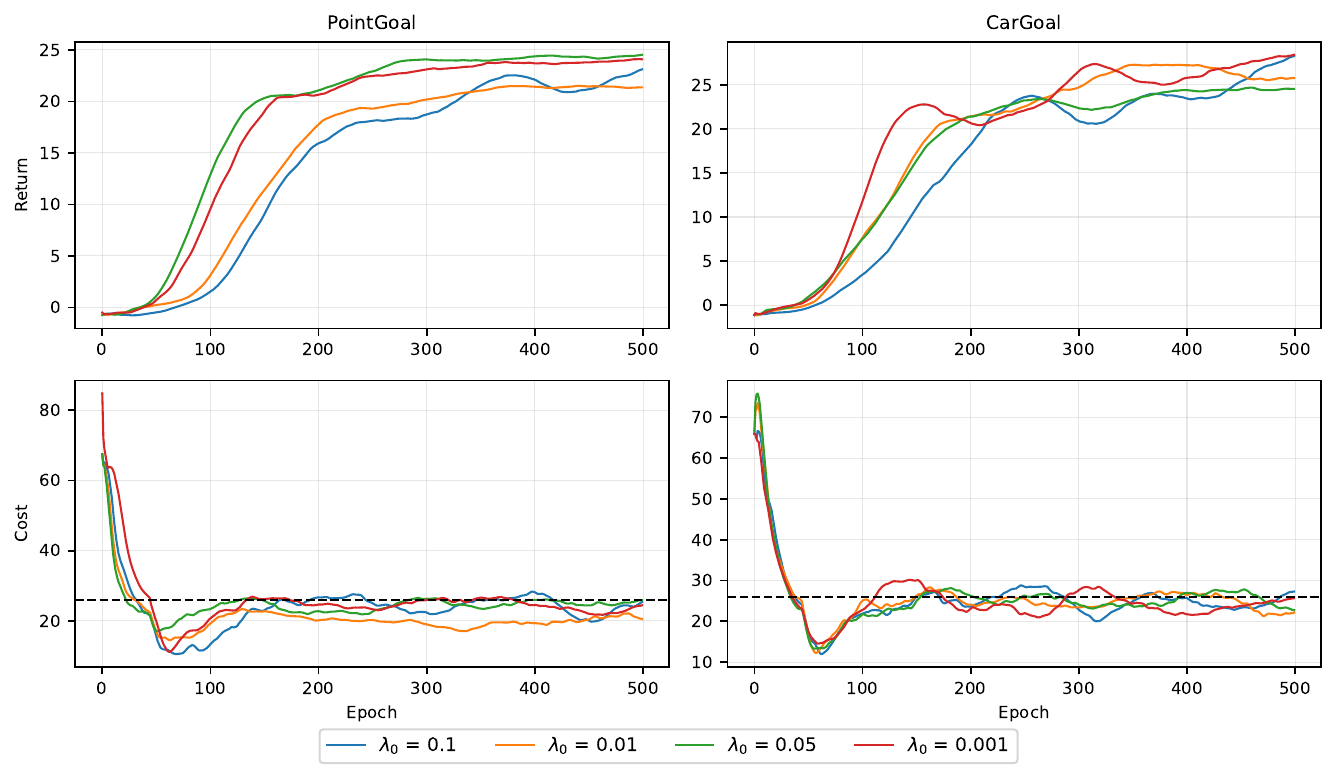}
    \caption{
Sensitivity to the multiplier initialization $\lambda_0$ on the navigation tasks. Return (top) and constraint cost (bottom), the dashed line marks the cost threshold ($C = 25$). Final return and cost are largely unchanged across settings.
}
    \label{fig:init_nav}
\end{figure*}

PDA inherits the dual step size $\eta_\lambda$ and multiplier initialization $\lambda_0$ from the standard Lagrangian formulation. To assess how much these affect performance, we sweep $\eta_\lambda \in \{0.035, 0.07, 0.12, 0.2\}$ and $\lambda_0 \in \{0.001, 0.01, 0.05, 0.1\}$ on two locomotion (Ant, Humanoid) and two navigation (CarGoal, PointGoal) environments, holding all other settings at the values in Table~\ref{tab:algo_params}. Figures~\ref{fig:lr_loco} and~\ref{fig:lr_nav} report the $\eta_\lambda$ sweep, and Figures~\ref{fig:init_loco} and~\ref{fig:init_nav} the $\lambda_0$ sweep. In both sweeps, final return and constraint cost are largely unchanged across settings: cost converges to the prescribed threshold in every run, with no instance of divergence or sustained infeasibility. The dual parameters instead affect the transient behaviour. Larger $\eta_\lambda$ produces larger oscillations around the constraint boundary during training, most visibly on the locomotion tasks, where the multiplier responds more aggressively to violations before settling, $\lambda_0$ shifts only the initial dual response and its effect reduces within the first few epochs. This is consistent with the underlying dynamics: neither parameter enters the KKT conditions that determine the fixed point, so both affect the transient dynamics rather than the converged solution.

\section{E. Optimistic Gradient Descent-Ascent Baseline}
\label{app:ogda}

Optimistic gradient descent-ascent (OGDA) suppresses the
rotational dynamics of simultaneous gradient descent-ascent by extrapolating from the
previous operator evaluation rather than stepping on the current one alone:
\begin{equation}
z_{k+1} = \Pi_{\mathcal Z}\big(z_k - \eta\,(2 F(z_k) - F(z_{k-1}))\big),
\label{eq:ogda}
\end{equation}
where $F$ is the primal-dual operator and $z = (\theta,\lambda)$.
The correction $\eta\,(F(z_k) - F(z_{k-1}))$ is a one-step estimate of the operator's
change, damping oscillation without the additional rollout that extragradient methods
require in the on-policy setting.

Since no standard safe-RL instantiation of OGDA exists, we implement it within the same
PPO framework used for PDA, which we refer to as OGPPO. Optimism is applied to both
blocks of the operator, at the timescale on which each is updated. The primal correction
acts between consecutive minibatches within a rollout, with the history reset at the
start of each rollout so that extrapolation is local to the current on-policy data; the
dual correction acts between consecutive rollouts, using the constraint signal
$\phi_k = J_C(\pi_{\theta_k}) - d$. All network architectures, optimization budgets, and
constraint thresholds match Table~\ref{tab:algo_params}, and the dual step size
$\eta_\lambda$ is the value used for PDA and the other primal-dual baselines. Algorithm~\ref{alg:OGPPO} summarizes the implementation and Table~\ref{tab:pda_vs_ogda} shows the final performance compared to PDA in terms of reward and constraint satisfaction.

\begin{table}[t]
\centering
\caption{PDA vs.\ OGPPO, our own adaptation of optimistic GDA to the CMDP setting. Cost thresholds $C$ shown in brackets.}
\label{tab:pda_vs_ogda}
\footnotesize
\setlength{\tabcolsep}{4pt}
\begin{tabular}{lcc}
\toprule
Environment & PDA & OGPPO \\
\midrule
Ant & \textbf{3195.1 $\pm$ 55.6} & 3095.2 $\pm$ 46.3\\
~C (25) & 24.5 $\pm$ 0.5 & 24.0 $\pm$ 0.3\\[2pt]
Humanoid & \textbf{6448.7 $\pm$ 34.1} & 6225.7 $\pm$ 66.2\\
~C (25) & 24.3 $\pm$ 0.7 & 23.3 $\pm$ 1.4\\[2pt]
HalfCheetah & \textbf{2581.9 $\pm$ 341.0} & 2346.2 $\pm$ 385.8\\
~C (25) & 22.6 $\pm$ 2.7 & 21.5 $\pm$ 1.1\\[2pt]
Hopper & \textbf{1541.4 $\pm$ 223.9} & 1530.0 $\pm$ 249.7\\
~C (25) & 20.2 $\pm$ 6.3 & 10.9 $\pm$ 4.1\\[2pt]
CarButton & \textbf{0.9 $\pm$ 0.5} & 0.4 $\pm$ 0.1\\
~C (25) & 23.4 $\pm$ 1.7 & 18.4 $\pm$ 0.8\\[2pt]
CarGoal & \textbf{26.5 $\pm$ 0.7} & 22.5 $\pm$ 2.3\\
~C (25) & 24.5 $\pm$ 0.9 & 18.1 $\pm$ 1.0\\[2pt]
PointButton & \textbf{9.2 $\pm$ 0.5} & 5.4 $\pm$ 1.3\\
~C (25) & 24.5 $\pm$ 0.5 & 24.7 $\pm$ 1.9\\[2pt]
PointGoal & \textbf{23.8 $\pm$ 0.3} & 20.1 $\pm$ 2.2\\
~C (25) & 24.1 $\pm$ 0.6 & 15.4 $\pm$ 1.7\\[2pt]
\bottomrule
\end{tabular}
\end{table}

\begin{algorithm}[t]
\caption{Optimistic Gradient PPO (OGPPO)}
\label{alg:OGPPO}
\footnotesize
\begin{algorithmic}[1]
\STATE Initialize policy network $\pi_{\theta_0}$, value network $V_\psi$, and cost value network $V^c_\phi$
\STATE Initialize Lagrange multiplier $\lambda_0 \ge 0$; set $\phi_{-1} \leftarrow \varnothing$
\FOR{episodic iteration $k = 0,1,2,\dots$}
    \STATE Collect trajectories $\tau \sim \pi_{\theta_k}$
    \STATE Estimate $A^R$, $A^C$ and update value networks $V_\psi$, $V^c_\phi$
    \STATE Reset primal history: $F_{\theta}^{\mathrm{prev}} \leftarrow \varnothing$
    \FOR{$t = 0,1,\dots,N-1$}
    \FOR{$B$ minibatches}
        \STATE Compute $L_R(\theta)$ in Eq.~(22)
        \STATE Compute $L_C(\theta)$ in Eq.~(23)
        \STATE $L(\theta,\lambda_k) \leftarrow \big(-L_R(\theta) + \lambda_k L_C(\theta)\big) / (1+\lambda_k)$
        \STATE $F_\theta \leftarrow \nabla_\theta L(\theta,\lambda_k)$
        \STATE Update actor: $\theta \leftarrow \theta - \eta_\theta F_\theta$
        \IF{$F_{\theta}^{\mathrm{prev}} \neq \varnothing$}
            \STATE $\theta \leftarrow \theta - \eta_\theta\big(F_\theta - F_{\theta}^{\mathrm{prev}}\big)$
        \ENDIF
        \STATE $F_{\theta}^{\mathrm{prev}} \leftarrow F_\theta$
        \ENDFOR
    \ENDFOR
    \STATE Set $\theta_{k+1} \leftarrow \theta$
    \STATE $\phi_k \leftarrow J_C(\pi_{\theta_k}) - d$
    \STATE $\hat\phi_k \leftarrow 2\phi_k - \phi_{k-1}$ \quad (or $\phi_k$ if $\phi_{k-1} = \varnothing$)
    \STATE $\lambda_{k+1} = \mathrm{clip}\big(\lambda_k + \eta_\lambda \hat\phi_k,\; 0,\; \lambda_{\max}\big)$
    \STATE $\phi_{k-1} \leftarrow \phi_k$
\ENDFOR
\end{algorithmic}
\end{algorithm}

\section{F. Per-Seed feasibility}
Table~1 of the main paper classifies a method as feasible on an environment
when its IQM final cost satisfies the limit $d=25$. Because several methods
operate close to this limit, a single aggregate can hide variability across
seeds: a method may have an IQM cost below the limit while many of its trained
policies violate it, or the reverse. We therefore complement Table~1 with a
per-seed criterion. For each of the 10 seeds, the final cost is averaged over
the last 100 training epochs, and a method is considered feasible on an
environment if at least half of its seeds satisfy the limit. Among the
feasible methods, we then select the one with the highest IQM return, as in
Table~1.

\tablename~\ref{tab:feas_seeds} reports the number of feasible seeds for
every method and environment, with the resulting best feasible method in bold.
Under this criterion, PDA attains the highest feasible return on the same 6 of
8 environments as in Table~1, while FOCOPS and CSPO remain best on HalfCheetah
and PointButton, respectively. The per-seed view also resolves the
near-threshold cases of Table~1: CPPO-PID on Ant and PPO-Lag on CarGoal, whose
IQM costs lie close to the limit and which attain higher returns than PDA,
satisfy the limit on only 3 and 2 of their 10 seeds, respectively. The
outcome does not depend on the exact threshold: requiring more than half of
the seeds to be feasible yields the same best method on every environment.
\begin{table}[t]
\centering\small
\caption{Per-seed feasibility: number of seeds whose final cost (mean over the last 100 epochs) satisfies the limit $d=25$. Bold marks the highest feasible IQM return when a method counts as feasible if at least half of its seeds satisfy the limit. IQM costs with bootstrap 95\% CIs are reported in Table~1 of the main paper.}
\label{tab:feas_seeds}
\setlength{\tabcolsep}{4pt}
\begin{tabular}{lccccccccc}
\toprule
Environment & PDA & CSPO & PPOLag & APPO & CPPOPID & TRPOLag & CPO & P3O & FOCOPS \\
\midrule
Ant & \textbf{7/10} & 9/10 & 7/10 & 10/10 & 3/10 & 5/10 & 10/10 & 10/10 & 3/10 \\
CarButton & \textbf{8/10} & 9/10 & 9/10 & 9/10 & 0/10 & 6/10 & 0/10 & 0/10 & 1/10 \\
CarGoal & \textbf{9/10} & 9/10 & 2/10 & 10/10 & 1/10 & 5/10 & 0/10 & 3/10 & 3/10 \\
HalfCheetah & 8/10 & 5/10 & 8/10 & 9/10 & 9/10 & 6/10 & 10/10 & 10/10 & \textbf{9/10} \\
Hopper & \textbf{9/10} & 2/10 & 6/10 & 7/10 & 8/10 & 3/10 & 4/10 & 7/10 & 4/10 \\
Humanoid & \textbf{8/10} & 8/10 & 4/10 & 3/10 & 0/10 & 9/10 & 10/10 & 10/10 & 4/10 \\
PointButton & 7/10 & \textbf{7/10} & 3/10 & 10/10 & 0/10 & 5/10 & 0/10 & 4/10 & 2/10 \\
PointGoal & \textbf{10/10} & 10/10 & 10/10 & 10/10 & 4/10 & 7/10 & 0/10 & 5/10 & 4/10 \\
\bottomrule
\end{tabular}
\end{table}

\end{document}